%% file: iclr2027_conference.tex
\documentclass{article} 
\usepackage{iclr2027_conference,times}

\input{math_commands.tex}

\usepackage{hyperref}
\usepackage{url}
\usepackage{amsmath}
\usepackage{graphicx}
\usepackage[capitalize]{cleveref}
\usepackage{booktabs}
\usepackage{xspace}
\usepackage{tabularx}
\usepackage{wrapfig}
\usepackage{multirow}
\usepackage{xcolor}
\usepackage{enumitem}

\newcommand{\eg}{\textit{e.g.\xspace}}
\newcommand{\ie}{\textit{i.e.\xspace}}

\newcommand{\method}{\textsc{Steppy}}
\newcommand{\movebench}{\textsc{MoveBench}}

\title{
\method{}: 
multi-scale, multi-species \\wildlife movement forecasting
}

\author{Justin Kay\\
MIT\\
\texttt{kayj@mit.edu} \\
\And
Scott W. Forrest \\
University of Tasmania\\
\texttt{scott.forrest@utas.edu.au} \\
\And
Sara Beery \\
MIT \\
\texttt{beery@mit.edu}
}

\iclrfinalcopy 
\begin{document}

\raggedbottom

\maketitle

\begin{abstract}
Reliable forecasts of wildlife movement would enable numerous advances in ecology and conservation, but forecasting wildlife movement is a challenging predictive task, requiring models to represent complex, heterogeneous, and multi-scale movement across species and individual animals. 
Recent empirical studies indicate that even state-of-the-art wildlife movement forecasting methods only modestly outperform simple statistical approaches, 
even when leveraging complex environmental predictors.
Further, existing methods are typically specialized for individual species and for specific predefined forecasting horizons, though research in ecology indicates that movement patterns may be shared across taxa and across different scales of movement.
We propose a new movement forecasting model, \method, that produces movement forecasts for any species and any time horizon dynamically at prediction time, leveraging ecologically-inspired architectural designs that enable it to learn useful and shared patterns across species and spatiotemporal scales. 
\method{} outperforms existing state-of-the-art forecasting methods significantly, improving probabilistic forecasting by 18\% on future trajectories from individuals who appear in the training data and 20\% on trajectories for held-out individuals, even without incorporating any
environmental predictors. 
Code, models, and data will be made public at \href{https://github.com/justinkay/steppy}{github.com/justinkay/steppy}.
\end{abstract}

\section{Introduction}

Wildlife movement is a complex, multi-scale phenomenon that shapes ecosystems around the world~\citep{nathan2008movement}.
Advances in animal tracking technology from the past several decades---such as lightweight GPS hardware to track animals of diverse shapes and sizes across all corners of the globe---have provided scientists and decision makers with unprecedented insight into global-scale wildlife movement patterns and their consequences~\citep{kays2015terrestrial,cagnacci2010animal}.
By analyzing this data we are beginning to understand how and why animals migrate~\citep{aikens2022viewing, mouritsen2018long,jesmer2018ungulate}, how to mitigate human-wildlife conflict~\citep{blondin2020combining,block2011tracking,pekarsky2021using}, and how anthropogenic activity influences and is influenced by movement~\citep{oliver2026interacting,tucker2023behavioral}.

The ability to reliably \textit{forecast} future movement of individual animals could revolutionize conservation decision-making, for example by providing early warning signs of changes in migration patterns
\citep{gomez2025understanding, forrest2026predictivereview}.
However, predictive methods are not yet capable of robustly forecasting wildlife movement across species, scales, and ecosystems~\citep{kay2026movebenchbenchmarkglobalscalewildlife}. Existing methods, most notably step selection functions (SSFs; ~\cite{fortin2005wolves,avgar2016integrated}), largely originated as descriptive statistical models designed to make inferences about the impacts of various environmental factors on individual wildlife movement. SSFs were not specifically designed for forecasting, and 
 they struggle to generalize in this context
 ~\citep{kay2026movebenchbenchmarkglobalscalewildlife}. Current state-of-the-art predictive movement methods---all deep learning extensions of SSFs~\citep{forrest2026predicting,cifka2023moveformer,fronville2026analyzing}---only modestly outperform simple statistical approaches for predicting movement, and often generalize worse to new individuals than simply drawing random movements from population-level movement distributions~\citep{kay2026movebenchbenchmarkglobalscalewildlife}. 

We identify several weaknesses in current predictive methods. 
\textbf{First,} almost all existing methods are Markovian---they predict an animal's next movement conditioned only on its current location and bearing.
This means that important behavioral properties such as behavioral persistence and spatial memory are ignored or included simplistically as a derived spatial covariate \citep{kim2024ssfmemory}, despite their influence on wildlife movement \citep{fagan2013spatialmemory, toledo2020cognitive}.
\textbf{Second,} almost all existing methods are fit and evaluated on a single study of a single species, thus limited to the available data for that species, and do not have the capability to learn inter-species movement similarities and differences. 
The only exception is MoveFormer~\citep{cifka2023moveformer}, which uses a transformer~\citep{vaswani2017attention} to predict the next movement conditional on both taxonomy and a sequence of recent movements. This has led to state-of-the-art generalization performance~\citep{kay2026movebenchbenchmarkglobalscalewildlife}, yet empirically we find that its contextual reasoning is still limited.
\textbf{Third,} most forecasting methods assume temporal regularity in locations and are designed to forecast at a single time horizon, requiring retraining to forecast at different horizons and limiting shared information across scales. 

We introduce \textbf{\method{}, the first multi-scale, multi-species wildlife movement forecasting model.}
\textit{Multi-scale:} \method{} removes the need to train and predict at a fixed time horizon and learns to reason across scales when predicting future movement. \textit{Multi-species:} \method{} is able to learn movement patterns across species, and predicts better than single-species models. \textbf{\method{} outperforms all prior work by a large margin}, improving probabilistic forecasting by 18\% on future points from individuals who appear in the training data and 20\% on new individuals who do not, by leveraging several ecologically-inspired architectural components including a novel relative spatiotemporal positional encoder and random Fourier basis spatial decoder.
 Finally, \textbf{\method{} harnesses long-term contextual movement history} to improve predictions, and we show quantitatively and qualitatively that \method{}'s predictions continue to improve as we increase contextual movement history.


\section{Background}
\label{sec:background}

\textbf{Wildlife movement data and terminology.}
Ecologists and conservationists use deployed on-animal sensors (\eg{} GPS-based radio-telemetry tags~\citep{cagnacci2010animal}) to collect information about animal movement.
We define an animal movement \textit{study} as a deployment of on-animal sensors to a population of animals.
Studies typically focus on a single species, but range in the number of devices deployed, the sampling rates, and how long they record for.
Data is often highly expensive and challenging to collect,
but the scale of collected data is undeniable: there are now over twelve billion logged animal locations on the animal tracking data repository Movebank~\citep{web205Movebank}.

Formally, let \(\mathbf{L}_t \in \mathbb{R}^2\) denote an animal's location at time \(t\), represented as a random vector in metric Cartesian coordinates, and let \(\boldsymbol{\ell}_t\) denote the observed location.
Animal-mounted GPS devices collect sequences of time-stamped observed locations, denoted $(\boldsymbol{\ell}_{t_0}, t_0), \ldots, (\boldsymbol{\ell}_{t_n}, t_n)$ with $t_0 < t_1 < \dots < t_n$.
It is common to define the basic unit of an animal movement sequence as a \textit{step}, optionally with an associated \textit{turn angle}. A step is a straight-line segment between successive locations in a sequence of observations of an individual animal, and a turn angle is the change in bearing between successive steps. That is, the $i$th \textit{step} is the movement from $\boldsymbol{\ell}_{t_{i-1}}$ to $\boldsymbol{\ell}_{t_i}$, with \textit{step length} $r_i = \lVert \boldsymbol{\ell}_{t_i} - \boldsymbol{\ell}_{t_{i -1}}\rVert$.
For a step \(i\) with \(r_i>0\), its \textit{bearing} is
$
\alpha_i = \operatorname{atan2}\!\left((\boldsymbol{\ell}_{t_i} - \boldsymbol{\ell}_{t_{i-1}})_2, (\boldsymbol{\ell}_{t_i} - \boldsymbol{\ell}_{t_{i-1}})_1\right)
$. Then, for $i \geq 2$ within a burst, when both bearings are defined, its \textit{turn angle} is
$
\theta_i = \operatorname{wrap}(\alpha_i - \alpha_{i-1}),
$
where $\operatorname{wrap}(\cdot)$ maps angles to $(-\pi, \pi]$.

It is also common to partition this sequence into temporally contiguous subsequences called \textit{bursts}, so that unusually long gaps between observations (due to, \eg, GPS reception issues or tag redeployment) are not treated as continuous movement. 
Bursts are often thinned by subsampling observations to be approximately regularly spaced, in order to analyze movement characteristics at some time interval $\tau$ of interest. We refer to these as \textit{$\tau$-horizon bursts.}

\textbf{\movebench.}
We evaluate the performance of \method{} on \movebench~\citep{kay2026movebenchbenchmarkglobalscalewildlife}, the first and only large-scale benchmark for probabilistic wildlife movement forecasting. \movebench{} comprises 2.5M GPS trajectory data points from over 800 individuals of 110 different species of wildlife. These data are sourced from 147 independent observational studies, each with up to 10 individuals of 1–2 species.

\movebench{} formalizes probabilistic wildlife movement forecasting as follows.
Given a desired forecast horizon $\tau > 0$, the goal is to predict a distribution over where an individual animal is likely to be $\tau$ units of time in the future, \ie, over . 
Let $c_{t}^{(\tau)}$ denote any contextual information available at a forecast origin $(\boldsymbol{\ell}_{t}, t)$, which may contain past locations and other conditioning information and may depend on $\tau$. 
Then, formally, the task is to model the conditional predictive distribution of $\mathbf{L}_{t+\tau}$,
\begin{equation}
P\!\left(\,\cdot \mid c_{t}^{(\tau)}, \tau\right).
\label{eq:pred}
\end{equation}


\movebench{} evaluates predictions using the \textbf{\textit{energy score}~(ES)}, a proper scoring rule taking the following form:
\[
\operatorname{ES}\!\left(P,\,\boldsymbol{\ell}_{t+\tau}\right)
=
\underbrace{
\mathbb{E}_{\tilde{\mathbf{L}}\sim P}
\bigl\|\tilde{\mathbf{L}}-\boldsymbol{\ell}_{t+\tau}\bigr\|_2
}_{\text{expected Euclidean error of forecast}}
-
\frac{1}{2}
\underbrace{
\mathbb{E}_{\tilde{\mathbf{L}},\tilde{\mathbf{L}}'\overset{\mathrm{iid}}{\sim} P}
\bigl\|\tilde{\mathbf{L}}-\tilde{\mathbf{L}}'\bigr\|_2
}_{\text{spread of forecast}}.
\]
Where $P$ is a $\tau$-horizon predictive distribution for the future location $\mathbf{L}_{t+\tau}$ issued at time $t$ (as in \cref{eq:pred}), 
and $\boldsymbol{\ell}_{t+\tau}$ is the ground truth location at time $t+\tau$.
Lower values represent better forecasts. 
The ES rewards probabilistic forecasts that both accurately predict the next location (the first term) and appropriately represent uncertainty (the second term). Like all proper scoring rules, it is minimized in expectation by predicting the true conditional distribution of the future location~\citep{gneiting2007strictly}. 

\movebench{} proposes evaluation of wildlife movement forecasting at four forecast horizons: $\tau \in \{ \text{1 hour}, \text{12 hours}, \text{1 day}, \text{7 days}\}$. It tests methods at each horizon over two distinct generalization challenges: \textbf{(1) a \textit{temporal} test set}, which evaluates how well methods forecast future movement of individuals included in the training set, and \textbf{(2) an \textit{individual} test set}, which evaluates how well methods forecast movement of individuals not included in the training set.

\section{Method}
\label{sec:method}

\input{figs_latex/method} 

To represent trajectories and generate predictions, \method{} utilizes an autoregressive transformer architecture~\citep{vaswani2017attention} in combination with
a novel input representation and spatiotemporal encoding, probabilistic movement decoder, and multi-scale training strategy. 
See \cref{fig:method}.


\textbf{Sequence-level inputs}. 
We enable multi-scale, multi-species forecasting via several sequence-level inputs that condition the model on the scale and species of the queried forecast.
First, we enable \method{} to extract scale-specific representations by conditioning on 
\textbf{(1) the queried forecast horizon $\tau$ itself}; and \textbf{(2) a $\tau$- and individual-specific spatial scale}, which is a summary statistic computed from the training data of the study containing the animal of interest. Specifically, we use the same summary statistic used by \movebench\ to determine the spatial domain of its output maps,
\begin{equation}
d_k(\tau) = \min\left(2Q_{0.95}(D_{\tau}),Q_{0.99}(D_{\tau})\right),
\label{eq:spatial}
\end{equation}
where $Q_p$ denotes the empirical $p$-quantile and $D_{\tau}$ is the collection of valid step lengths over horizon $\tau$, pooled across training individuals in the study containing the animal of interest. This represents an estimate of the maximum distance the animal is likely to move in $\tau$ units of time.
We condition \method{} on these spatiotemporal scales by prepending its input sequence with one token for each, with features $\log(\tau / 1 \text{ hour})$ and $\log(d(\tau) / 1 \text{ meter})$ respectively. Each is projected to the model's hidden dimension (see Encoder section below) and summed with a learned token-type embedding.

The final sequence-level input is \textbf{(3) a taxonomic representation of the queried animal's species.} To enable learning shared patterns across different taxonomic ranks, we encode the class, order, family, genus, and species as learned tokens. See Appendix Sec.~\ref{app:seq_input} for implementation details.

\textbf{Observation inputs.} The remainder of the inputs to \method{}  represent observations---locations and times at which the animal was observed. 
Each corresponds to a single recorded GPS point. We use observations in two ways: first, as tokenized inputs to the encoder, and then again to create relative positional encodings for each token as described below. Notably, the actual features that are tokenized include \textit{date and time features only}; all spatial information is deferred to the relative positional encoding. 
See Appendix Sec.~\ref{app:seq_input} for details on how we construct date and time features.

\textbf{Encoder.} \method's encoder is a transformer~\citep{vaswani2017attention} with causal self-attention on the observations. That is, we create a self-attention mask that enforces that all observations can only attend to observations that occurred before them. All tokens can attend to the sequence-level tokens for forecast horizon, spatial scale, and taxon. By default, we use a four layer transformer with 12 attention heads per layer, each with 64 channels, and hidden dimension 768, which gave the best trade-off between computation and validation-set performance when trained on \movebench. 

\textbf{Relative spatiotemporal positional encoding.} 
Positional encodings provide transformers---which are otherwise permutation equivariant---with information about the positions of tokens within an input sequence.
Traditionally, a \textit{position} in this context refers to a token's index in the sequence. 
While appropriate for text or regularly spaced sequences, this index-based approach is less suited to wildlife movement data, where temporal intervals between  successive observations can vary greatly.

Instead, we propose a new positional encoding that directly captures \textit{relative spatiotemporal distances between observations in physical space and time,} rather than differences in sequence indices. 
We implement this as a three-dimensional extension of rotary positional encodings (RoPE; \cite{su2024roformer}), which encode \textit{relative} positional relationships directly within self-attention rather than adding them to token embeddings. RoPE works by rotating query and key vectors by position-dependent angles, such that their dot products depend on the relative positions of tokens. We extend this mechanism to three dimensions---$x$, $y$, and time---and rotate queries and keys according to physical distance and time between them.
To facilitate forecasting at various horizons, we normalize spatial and temporal distances by the spatial scale ($d_k$; \cref{eq:spatial}) and duration ($\tau$) of each prediction task, making spatiotemporal relationships more comparable across forecast horizons.

Specifically, for observation $(\boldsymbol{\ell}_{t_i}, t_i)$, we define normalized spatiotemporal coordinates $\mathbf{p}_i = (\ell_{t_i,x}/d(\tau),\; \ell_{t_i,y}/d(\tau),\; t_i/\tau)$, where $d > 0$ is a spatial scale and $\tau$ is the forecast horizon. For each of the three coordinates, RoPE rotates pairs of query and key features by angles proportional to that coordinate at a set of fixed frequencies. Consequently, the attention score between observations $i$ and $j$ depends on the differences between these rotation angles, and therefore on their normalized relative offset $\mathbf{p}_j-\mathbf{p}_i = ((\ell_{t_j,x}-\ell_{t_i,x})/d(\tau),\; (\ell_{t_j,y}-\ell_{t_i,y})/d(\tau),\; (t_j-t_i)/\tau)$. We use fixed axial RoPE as in \citet{heo2024rotary} with base frequency $10{,}000$ as in \cite{su2024roformer}, applied separately to $x$, $y$, and time and only applied to observation tokens.
Our implementation allocates 24 of the 64 channels per layer to each spatial coordinate and 16 to time. 

\textbf{Decoder.} \method{} outputs probability maps over plausible future locations. As proposed in \movebench, we represent this prediction as a discrete 101$\times$101 grid spanning
$2d_k(\tau)$ (\cref{eq:spatial}) in both directions relative to the current observation. We concurrently predict a forecast for every observation in the sequence regardless of how many predecessor observations it has, so that the model learns to forecast with different amounts of context.

To construct these maps, we transform the final hidden representation of each observation token to a two-dimensional spatial map. Rather than directly projecting the hidden representations to 10,201 grid-cell logits---one per cell on the 101$\times$101 grid, which would be computationally expensive---we factorize the output projection through a lower-dimensional embedding space. 
Specifically, we project each hidden observation representation $\mathbf{h}_i$ into a query vector $\mathbf{q}_i = W_q\mathbf{h}_i$ and take its dot product with a learned embedding $\mathbf{e}_g$ for every grid cell $g$. The dot product $\mathbf{q}_i^\top \mathbf{e}_g$ therefore produces a compatibility score between the current location and each candidate future cell. 

These grid-cell embeddings are generated by a coordinate-based MLP using random Fourier features~\citep{rahimi2007random,tancik2020fourier} to capture spatial variation at multiple frequencies. 
For each grid cell with spatial coordinates $\mathbf{u}_g \in \mathbb{R}^2$, we compute $\mathbf{e}_g = f_\theta(\gamma(\mathbf{u}_g))$, where $\gamma(\mathbf{u}) = [\cos(2\pi B\mathbf{u}); \sin(2\pi B\mathbf{u})]$, $f_\theta$ is an MLP, and $B \in \mathbb{R}^{m\times 2}$ is a fixed matrix of $m$ random frequency vectors sampled from a Gaussian distribution~\citep{tancik2020fourier}.
A softmax over the grid-cell compatibility scores
$\{\mathbf{q}_i^\top \mathbf{e}_g\}_{g=1}^{10{,}201}$
converts them into a probability distribution.

\textbf{Multi-scale training. }
Our goal is to train \method{} to make forecasts for any continuous time horizon for any animal. 
At every training iteration, for a given minibatch size $B$ and sequence length $N$, we: \textbf{(1)} Select a forecast horizon. Empirically, we find that shorter forecast horizons require more training steps to converge. We therefore sample $\tau \sim p(\tau)$, where $p(\tau) \propto \tau^{-1.25}$ for $\tau \in [20\,\text{min}, 7\,\text{days}]$, allocating more training iterations to shorter horizons. We set the sampling exponent to $1.25$ based on validation experiments. \textbf{(2)} Select $B$ studies for the batch. We sample uniformly across all studies.
\textbf{(3)} Sample a single trajectory of length $\le N$ from each of the $B$ studies. We first sample an observation at random from the study, which becomes the final point in our context window (the ``current location''), and take the $N-1$ previous steps as our training  sequence, padding if neccesary to build a sequence of length $N$. In our experiments, $B=8$ and $N=512$ by default based on validation performance.

\textbf{Additional training data outside of \movebench.} \movebench's preprocessing involves subsampling individuals (5–10 per study),  trajectory lengths (maximum of two years of observations per individual), and sampling rates (maximum of one observation per hour). To explore the impact of training data scale on predictive performance, 
we additionally download all raw data from the 147 publicly-available studies in the benchmark and add every trajectory from every individual to our training set, sampled at a maximum of one observation every 20 minutes.
To prevent leakage with the \movebench\ test data, we only include observations from before the earliest time point in that study's temporal test set, so there is no temporal overlap between training and test data. This process adds an additional 19,093,436 training observations from an additional 3,908 individuals. As \method{} does not require access to environmental features, adding this data is simple. For baselines which \textit{do} require environmental features, the storage and processing requirements are prohibitive. For fair comparison with other methods---which are trained only on the original \movebench\ training set---we report results with and without this additional training data.

\section{Experiments}


We evaluate \method{} on \movebench{} and compare against the following baselines:

\textbf{(1)~Don't move}, a simple deterministic baseline that always predicts that the animal remains in its current location. 
This provides an interpretable point of comparison, since raw energy scores 
scale with the average movement distance of the animal. 

\textbf{(2)~Correlated random walk (CRW; \citet{gillis1955correlated}), \citet{kareiva1983analyzing})}, a simple probabilistic baseline that predicts \textit{steps} and \textit{turns} according to Gamma and von Mises distributions fit to a study's training-set step lengths and turn angles, respectively (see definitions in \cref{sec:background}).
CRWs are widely used as simple models of animal movement in ecology~\citep{fagan2014correlated}.
We construct spatial forecasts by projecting these distributions onto the spatial domain surrounding each forecast origin, using the animal's most recent direction of movement as a reference for turn angles.

\textbf{(3)~Integrated step selection functions (iSSF; \cite{avgar2016integrated})}. iSSFs model movement as a process of \textit{habitat selection}, whereby an individual chooses where to go next based on environmental conditions at candidate future locations and the movement characteristics associated with reaching them.
This is typically implemented as a discrete choice model trained with conditional logistic regression, where the choices are sampled candidate movement locations.
Candidates include the observed next location as well as 
$n_{\mathrm{cand}}$ additional locations sampled from a CRW fit to the training data.
An iSSF then predicts movement probabilities over this set as a function of environmental features at each location and movement features (\eg, step length and turn angle) required to reach it.
At prediction time, we evaluate the fitted model over the same $101\times101$ grid as \movebench{}, centered at the forecast origin and spanning $2d_k(\tau)$ along each spatial axis (see \cref{eq:spatial}), and normalize the resulting scores to obtain a spatial probability map.

\textbf{(4)~deepSSF \citep{forrest2026predicting}}.
deepSSF extends iSSFs by using convolutional neural networks to model habitat selection and movement.
Rather than sampling candidate locations, deepSSF processes a $101\times101$ environmental raster centered around each forecast origin and directly predicts probabilities for each cell. 
Separate habitat selection and movement subnetworks are combined to produce a spatial probability map, trained using the observed future location. 

\textbf{(5)~MoveFormer \citep{cifka2023moveformer}}. MoveFormer uses a transformer~\citep{vaswani2017attention} to extend iSSFs to incorporate recent movement history, moving beyond the typical first-order Markov assumption. 
The model takes as input up to $n_{\text{hist}}$ observations from a $\tau$-horizon burst (see \cref{sec:background}). Input features include a representation of absolute geographic location, displacement from the preceding observation, and environmental covariates. 
At training time, $n_{\text{cand}}$ candidate locations are sampled from a CRW, as in a typical iSSF, alongside the observed future location.
The final hidden representation of each input token is projected into a query vector that attends to embeddings of candidate features, predicting probabilities over the candidate set.
As in iSSF, at prediction time we generate a probability map over the entire $101\times101$ grid evaluated by \movebench. 

MoveFormer is the most similar existing method to \method, but differs significantly in several respects. First, it is constrained to one forecast horizon $\tau$, requiring training a separate model for each desired $\tau$; \method{} can query any $\tau$ dynamically at prediction time. Second, its input tokens are restricted to approximately $\tau$-spaced observations and cannot accommodate irregular sampling rates except via thinning, which discards information; \method{} makes use of all recent observations regardless of sampling rate. 
Third, MoveFormer encodes positional information using absolute geographic locations and local displacements between successive observations;
\method{} explicitly encodes relative positions between all observations in history.



\textbf{Covariates and training.} In our experiments, iSSF, deepSSF, and MoveFormer use the best-performing hyperparameters from \citet{kay2026movebenchbenchmarkglobalscalewildlife}, including using AlphaEarth~\citep{brown2025alphaearth} features as environmental covariates. 
As per the original designs of each method, we fit the CRW, iSSF, and deepSSF independently per-study, and train MoveFormer across all studies. 

\subsection{Main forecasting results}

\input{figs_latex/results}

The main probabilistic forecasting results on \movebench{} are visualized in \cref{fig:mainresults}. We follow the evaluation protocol in \movebench{}: first, energy scores are computed across all individuals in each study at each forecast horizon. They are then normalized by the average movement distance in that study at that time horizon in order to make them comparable across studies and prevent animals with larger spatial ranges from dominating aggregate metrics. Per-study energy scores are aggregated according by taxonomic groups (bird, mammal, marine, and terrestrial reptile), and by the median travel distance of the individuals in the study. 
Recall that lower energy scores are better. 

\textbf{\method{} outperforms every baseline at every time horizon for every taxonomic/range grouping in both test sets}, often significantly, despite using no explicit environmental information at training or evaluation time (unlike many of the baselines). 
On average, \method{} outperforms the next best model by 18\% on the temporal test set---which contains future time points from individuals in the training set---and by 20\% on the individual test set---which contains held-out individuals that do not appear in training.
The largest improvements over the next-best model are a 22\% and 23\% reduction in ES for long-distance birds in the temporal and individual test sets, respectively. 

As also observed in \citet{kay2026movebenchbenchmarkglobalscalewildlife}, most existing methods are able to improve over simple baselines on the temporal test set, indicating they generalize to future points in time for training individuals, but most do not generalize as well to new individuals not seen during training. This trend is particularly pronounced for deepSSF, which sometimes generalizes poorly enough on novel individuals to underperform the ``don't move'' baseline. 
Generalizing to held-out individuals is difficult, and most methods do not consistently outperform a simple CRW on the individual test set.
\method{} is the only method to break this trend and consistently outperform the CRW (and all other methods) on held-out individuals. Compared to the CRW, \method's forecasts are 23\% better on both the temporal and individual test sets, compared to the next-best method's respective improvements of only 6\% and 2\% over CRW.

\input{figs_latex/breakdown}

\textbf{Test case breakdown.} In \cref{fig:transitions} (a) and (b), we quantitatively break down \method's improvements over the next-best method, MoveFormer, based on \textit{step lengths} and \textit{turn angles} between steps, computed at the four time horizons in \movebench. See Appendix \cref{app:fig3_details} for additional details.

In \cref{fig:transitions}a we break down test results by incoming and outgoing step lengths. For a given forecast origin $\boldsymbol{\ell}_i$, its incoming step is the $\tau$-horizon movement ending at $\boldsymbol{\ell}_i$, and its outgoing step is the $\tau$-horizon movement starting at $\boldsymbol{\ell}_i$. Here we define a ``short'' step as being $<0.1 \times$ the mean step length of the study, a ``medium'' step as $0.1–1 \times$ the mean, and a ``long'' step as greater than the mean. We find that the majority of \method's improvements (54\%) come from more accurately predicting that an animal maintains its most recent historical step patterns: \ie, a short step preceding a short step or a long step preceding a long step. We also see that 17\% of \method's improvement comes from cases where incoming step-length information is unavailable, which happens at the beginning of a sequence or burst.
When a burst boundary is encountered, MoveFormer truncates the context, discarding all observations before the beginning of the most recent burst that would otherwise be in the sequence. In contrast, \method{} includes historical tokens regardless of their temporal spacing, allowing it to incorporate more historical context across burst boundaries.
When analyzing turn angles (\cref{fig:transitions}b), we see that 36\% of \method's improvement over MoveFormer comes from better predictions of movement reversal, \ie, when an animal turns back toward its most recent location. 

We show qualitative examples of these improvements in \cref{fig:transitions}c. In the first two columns, \method{} makes use of recent short-to-medium length movements to predict that in the next step the animal will remain within a small range that it has been frequenting, while MoveFormer constructs a more diffuse prediction that assigns probability mass outside of the local area. In the rightmost column, a mallard (\textit{Anas platyrhynchos}) displays a pattern in recent history whereby it frequents two different locations repeatedly, reversing its trajectory between each visit. \method{} takes advantage of this context, predicting confidently that it will return to a commonly-visited location, whereas MoveFormer assigns high probability to the animal remaining in its current location.

\subsection{Ablation studies}
\label{sec:ablations}

\input{tables/ablations}
\input{figs_latex/context}

We ablate the key components of \method, and report results in \cref{tab:ablations}. For each row, we remove one component from \method{} and report the change in normalized ES averaged over all studies and timescales for each test set. Recall positive changes indicate worse performance. 

\textbf{Inputs and history.} We see that \method{} is relatively robust to the set of features used in the observation tokens. Switching our representation (time of day and day of year) for MoveFormer's (absolute latitude, longitude, time, step length and bearing) has a minimal effect, worsening performance on held-out individuals by approximately 1\%. Features for time of day improve predictive performance by 2–3\%, while day of year features have minimal effect. This indicates that \method{} has learned some diel movement patterns, but annual trends have either not been learned or are not useful for this data. Interestingly, including \textit{no features whatsoever} in the input tokens---making each observation a simple learned token---only reduces performance by approximately 2\%, indicating that most predictive performance gains stem from the spatial reasoning elsewhere in the network.

In contrast, observation history has a significant effect. We compare two history construction choices of MoveFormer to our decision to include all possible observation history in the context window: truncating the history at burst boundaries, \ie{} when there are long temporal gaps between observations (see \cref{sec:background}), and using steps spaced at the forecast horizon rather than all observations at their native sampling rate. 
Truncating at gaps leads to a 11–13\% performance drop, while using steps leads to an approximate 2\% performance drop. These results indicate that \method{} is able to make use of contextual observations despite sampling noise (\eg{} long gaps between fixes) or mismatch between sampling rates and forecast horizon. Importantly, \method{} learns useful patterns across scales: performance improves for longer forecast horizons when we include higher-temporal-resolution observations.

We further explore the use of movement history in \cref{fig:context} by varying the historical context seen by \method{} and MoveFormer at test time, from a single step (\ie{} current location only) up to the full context available. 
\method's performance improves significantly with more context (see \cref{fig:context}a), and we continue to see improvements up to a 512 context length (our default setting). On the other hand, MoveFormer benefits from some context but plateaus after just 4 historical observations.
In \cref{fig:context}c we show two qualitative examples of this on an example trajectory of an olive baboon (\textit{Papio anubis}). The predictions made by both methods with no historical observations are quite similar spatially, reflecting learned general movements of the species. Recall that MoveFormer, unlike \method{}, also has access to explicit environmental context, which leads to visible environmental artifacts from elevation changes in the landscape, but its energy score is worse. As more context is added, \method{}'s predictions improve significantly, tightening the forecast to reflect the recurring movement pattern exhibited by the individual.

We find taxonomic inputs modestly improve performance, up to 1.2\% on held-out individuals. Including the individual scale token explicitly also has minimal effect on predictive performance, however the model also has access to this scale information via the relative positional encoding.

\textbf{Space/time relative positional encoding. } 
Removing the relative temporal information from the positional encoding, so that only the day and time features from the observation input are available, reduces performance by 1–2\%. Removing the relative spatial information (replacing it with $x$ and $y$ features in the input token) has a larger effect of between 3–4\%. Removing the relative positional encoding entirely, instead relying on $x$ and $y$ features in the input tokens and using a standard index-based position encoding, worsens performance up to a 4.4\% performance drop on the temporal test.

\textbf{Decoder.} \method{} predicts a probabilistic spatial map, trained with a negative log-likelihood (NLL) loss. Replacing this objective with a simple regression head that predicts a $\Delta x, \Delta y$ is catastrophic, leading to a 65–75\% reduction in performance. Using MoveFormer's step-selection head---which is trained with NLL on subsampled candidate locations rather than the full output grid---leads to approximately 5\% worse performance, indicating that learning on the full spatial grid is useful. A simple linear decoder without Fourier features performs on par with our Gaussian Fourier approach, but with significant computational cost---7.84M parameters versus 180k for our proposed decoder.


\textbf{Other training techniques.} Incorporating additional training data beyond \movebench\ improves performance by 5–6\%. Training one model across studies---compared to training a single model per study---improves performance even more significantly on both held-out time points and held-out individuals (a 12.4\% and 9.5\% improvement respectively). 
This indicates that additional training data, even from different study systems, is helpful for learning general conditional predictive patterns of animal movement.
Training across forecast horizons---compared to a single model per horizon---improves performance by 1–2\%. 
Including fully continuous horizons into training (rather than training just at the four time horizons in \movebench) further improves performance by up to 0.5\% at those four horizons.
These takeaways are notable---from species to time horizons, a generalist model outperforms specialist models trained for each species or time horizon directly, further indicating \method's ability to share information across species and scales. 

\vspace{-5pt}
\section{Discussion and Conclusions} 
\label{sec:discussion}
\vspace{-5pt}

\method{} is the first multi-scale, multi-species model for forecasting wildlife movement, and it improves probabilistic forecasting over existing methods by 18\% on future points from known individual animals and 20\% on unknown individuals, a major step forward for the field. \method{} has numerous potential applications for understanding animal movement processes such as behavioral states, spatial memory, and cognitive maps, as well as practical applications in biodiversity conservation. We highlight key takeaways and opportunities for future work:

\textbf{\method{} can accurately predict wildlife movement without access to explicit environmental features.}
One interesting design decision of \method{} is the choice to predict wildlife movement \textit{without} explicit environmental context, which is in direct contrast to most prior wildlife movement forecasting methods. 
A notable outcome of this work is the discovery that \textit{higher predictive accuracy can be achieved without explicit access to environmental information than previously demonstrated}. This result highlights that important movement properties are contained in the structure of the observed movement trajectory, such as behavioral variability, spatial memory, and even environmental interactions (such as revisiting productive foraging locations), even if these properties are not labeled explicitly in the data.
\method{} is able to learn and use such implicit patterns to improve predictive performance. 
An additional benefit is that, by not requiring explicit environmental information, \method{} is significantly more lightweight to train and deploy both computationally and infrastructurally, while providing a strong foundation for future work that may combine \method{}'s powerful conditional movement predictions with explicit environmental or biological information.



\textbf {\method{} learns general \textit{and} species-specific movement patterns.}
The predictive performance of \method{} improves when training across taxa, even when explicit taxonomic information is not provided, and improves further with explicit taxonomic inputs. This suggests that pooling data across species provides useful training signal for learning general conditional movement patterns, even when these patterns differ considerably across species. This does not mean that \method{} is ``taxon-free'' without these labels, just as it is not ``environment-free'' without environmental labels---it may implicitly learn to leverage species-specific patterns in recent movement context.
An exciting direction for future work is to explore to what extent these derived patterns reflect ecological phenomena such as phylogenic, morphological, lifestyle, or size-based traits~\citep{Beumer2026-nl}.

\textbf{Opportunities to extend \method{}.}
\textit{Adding explicit environmental context.} 
Although \method{} produces highly accurate and realistic predictions, some predictive outputs, such as estimating landscape connectivity and testing hypothetical scenarios \citep{cowan2025impact, hofmann2024dispersal}, require a representation of the spatial landscape for animals to respond to. Providing a representation of environmental context may further improve \method{}'s performance and engender a wider range of applications.
\textit{Beyond next-step forecasting.} While \method{} is able to produce forecasts for any time horizon at prediction time, its forecasts can still be considered conditional \textit{next-step} predictions. 
The ability to additionally predict future paths directly---\ie{} multi-step predictions---could provide additional ecological insight into the possible routes animals take through landscapes. Extending this to even longer time horizons could enable more accurate predictions of longer-range phenomena such as space use and home ranging~\citep{signer2024simulating,potts2022assessing}.
\textit{Toward a foundation model for wildlife movement.} We have seen initial evidence that methods like \method{} can improve performance with additional training data. Further, \method{} (and the other movement forecasting baselines benchmarked here) operate solely on GPS data and remotely-sensed environmental data; incorporating other animal-borne sensors such as accelerometers may improve predictive performance and enable learning more fine-scale and transferable patterns across scales. The potential of such scaling is not yet well understood, and will required coordinated data collection efforts to address gaps and increase the diversity, scale, and representativeness of public movement data.

\clearpage

\subsection*{Acknowledgements}

JK and SaB were supported by NSF award 2330423, NSERC award 585136, and the MIT-Google Program for Computing Innovation. JK was additionally supported by NSF fellowship award 2313998. Any opinions, findings, and conclusions or recommendations expressed in this material are those of the authors and do not necessarily reflect the views of the funding organizations.

\bibliography{iclr2027_conference}
\bibliographystyle{iclr2027_conference}

\clearpage

\appendix
\section{Input tokenization details}
\label{app:seq_input}

\subsection{Conditioning on taxonomy} We design \method{} to make forecasts for an animal of any species at prediction time, and to learn shared patterns across taxa where it is helpful to do so. To enable this behavior, for each input sequence, we encode the taxonomy of the animal of interest into a single token that is prepended alongside the sequence-level scale tokens described above.
Because every individual in our dataset has the same kingdom (Animalia) and phylum (Chordata) we break down each individual's taxonomy into five ranks: class, order, family, genus, and species. 
We maintain a dictionary of all observed instances of each rank at training time which we use to tokenize each label. 
We learn a 128-dimensional token for each label at each rank, as well as a learned rank token that is shared across all examples. 
We then average these vectors over the known ranks and add a learned depth embedding indicating how many ranks are represented. 
Missing or unseen taxa truncate the lineage at the last known ancestor. We then project these features to the model's hidden dimension and sum them with a learned token-type embedding.

\subsection{Sequence tokenization}
In our design, each observation token contains features for the time of day and day of year that the observation occurred, providing context for learning daily and annual movement patterns. 
Each token encodes time of day in local mean solar time, $h_i$, and day of year, $d_i$, using circular features: $[\sin(2\pi h_i/24),\cos(2\pi h_i/24),\sin(2\pi d_i/325.25),\cos(2\pi d_i/325.25)]$. This representation respects the periodic nature of both variables and avoids artificial discontinuities at the boundaries of the daily and annual cycles. 
To tokenize, we project these features to the model's hidden dimension and sum them with a learned token-type embedding. 

\section{How we compute the comparisons for Figure~\ref{fig:transitions}}
\label{app:fig3_details}

To compute \method{}'s improvements relative to MoveFormer over different step lengths and turn angles, we use \movebench's thinning procedure at each time horizon, resulting in sequences of observations that are approximately $\tau$ time units apart. A step length represents the distance between each subsequent pair of locations, and a turn angle represents the change in bearing between subsequent pairs of steps. Contiguous sequences of evenly-spaced observations are maintained where possible; if there is a gap between observations of longer than $3\tau/2$, a new sequence is created. Step lengths and turn angles are only defined within contiguous sequences.
To compute the results in \cref{fig:transitions}, for every test case where \method{} produces a prediction with a lower energy score, we record its incoming step length, outgoing step length, and turn direction with respect to its incoming bearing. We then sum the individual energy score improvements within each category to determine their contribution to the overall improvement over MoveFormer.

\section{Additional Related Work}

\textbf{Forecasting non-wildlife movement.}
The most common trajectory data sources in the machine learning literature involve human and vehicle tracking~\citep{zheng2010geolife,yuan2010t,pkdd-15-predict-taxi-service-trajectory-i}. Early forecasting methods for vehicles or humans draw on statistical state-space and hidden Markov models, as well as recurrent architectures such as LSTMs for direct sequence forecasting \citep{langrock2012flexible,alahi2016social}. Contemporary methods leverage graph neural networks and transformer-based architectures to capture complex patterns in trajectory prediction, including tasks like single-step forecasting, multi-step prediction, and behavioral classification \citep{shi2021sgcn,shi2023tutr,fujii2025towards,wei2024plmtrajrec,zhu2024unitraj}. However, many of these methods are explicitly map-constrained: they assume movement happens only within fixed structures, like roads, and leverage this structure extensively~\citep{newson2009hidden,wang2022ltp}. Animal movement instead operates in continuous space, as well as at larger and more diverse spatiotemporal scales than is captured by existing human and vehicle benchmarks~\citep{kay2026movebenchbenchmarkglobalscalewildlife}. 
Further, animal movement is inherently stochastic, requiring probabilistic forecasts, whereas most human/vehicle methods focus on point predictions~\cite{shi2021sgcn,shi2023tutr,pellegrini2009you}.

\textbf{Wildlife movement forecasting.}
In ecological contexts, \textit{wildlife movement} has instead traditionally been conceptualized through the lens of \textit{habitat selection}, where movement is driven by an animal's assessment of environmental conditions at prospective destinations. This perspective underlies \textit{step-selection functions}~\citep{fortin2005wolves,avgar2016integrated}, which implement this conceptual framework as a binary classification task where models must differentiate between observed locations and unobserved alternatives based on environmental features and their movement behavior. Deep learning architectures have begun to gain popularity alongside the statistical models used in traditional step selection methods~\citep{forrest2026predicting,cifka2023moveformer,fronville2026analyzing}.

While not their original intended use, step-selection functions have been applied to forecast wildlife movement~\citep{signer2024simulating,rogers2025choices,signer1771estimating,potts2023scale,Hofmann2023connect,cowan2025impact,Westaway2025skinks,forrest2025predicting,forrest2026predictivereview}. Beyond step selection, a few works directly forecast movement for single studies, including southern elephant seals~\citep{medina2025improving}, sika deer~\citep{kazama2024sika}, and migratory gulls~\cite{wijeyakulasuriya2020machine}. 
Of these prior works only MoveFormer ~\citep{cifka2023moveformer} is capable of multi-species wildlife movement forecasting, and no prior work enables movement forecasts to be generated dynamically at any timescale. \method{} is the first work to enable both.

\section{Additional results}
\label{app:results}

\subsection{Energy score breakdown}
\label{app:energy}

Recall that the energy score can be broken down into two components  representing, informally, accuracy and uncertainty:
\begin{equation}
\operatorname{ES}\!\left(P,\,\boldsymbol{\ell}_{t+\tau}\right)
=
\underbrace{
\mathbb{E}_{\tilde{\mathbf{L}}\sim P}
\bigl\|\tilde{\mathbf{L}}-\boldsymbol{\ell}_{t+\tau}\bigr\|_2
}_{\text{expected Euclidean error of forecast}}
-
\frac{1}{2}
\underbrace{
\mathbb{E}_{\tilde{\mathbf{L}},\tilde{\mathbf{L}}'\overset{\mathrm{iid}}{\sim} P}
\bigl\|\tilde{\mathbf{L}}-\tilde{\mathbf{L}}'\bigr\|_2
}_{\text{spread of forecast}},
\label{apeq:energy}
\end{equation}
where lower energy scores represent better forecasts.

\begin{figure}
    \centering
    \includegraphics[width=\linewidth]{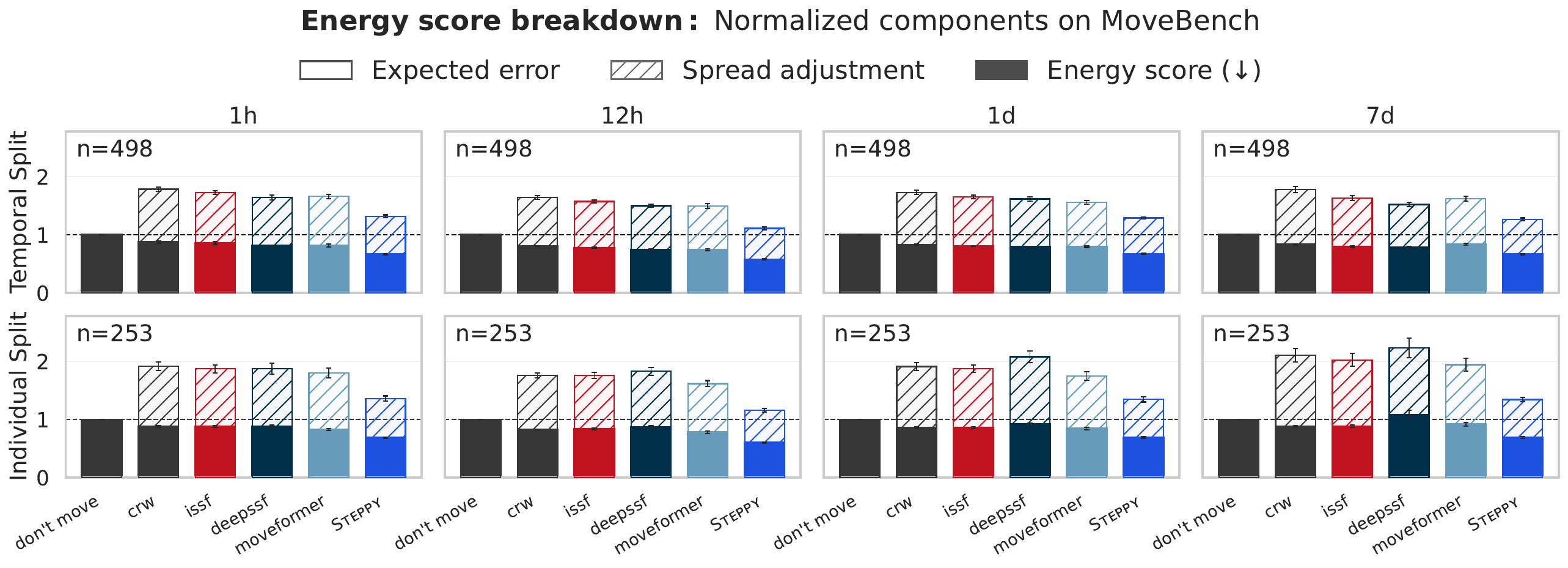}
    \caption{Breaking down the two components of the energy score (\cref{apeq:energy}): expected Euclidean error and forecast spread, on the main results on \movebench{} from \cref{fig:mainresults}. Recall that lower scores are better. 
    The outline of each bar indicates the expected Euclidean error of a method's predictions at a specified forecast horizon, averaged over all studies. 
    The hatched part of the bar indicates an offset due to forecast spread that is subtracted from the Euclidean error to form the final energy score, which is indicated by the solid bars.
    Notice that according to expected Euclidean error alone, every method is worse than the ``don't move'' baseline---this is because expected Euclidean error is not a proper scoring rule on its own, and is optimized by predicting the geometric median rather than predicting the true underlying distribution (see \cref{app:energy}, as well as \citet{kay2026movebenchbenchmarkglobalscalewildlife} and \citet{gneiting2007strictly}).
    Euclidean errors can be offset by the spread of a probabilistic forecast, but there is a tradeoff because spread can also increase average Euclidean error. 
    In expectation the combination of both terms rewards methods that predict the true underlying distribution---and, intuitively, every method outperforms the ``don't move'' baseline in most cases once the proper energy score is used.
    Overall, \method{} has both lower expected Euclidean error and tighter spread than other methods.}
    \label{fig:es_breakdown}
\end{figure}

The first term increases the overall energy score when predictions have worse average Euclidean prediction error, while the second term decreases the overall energy score when predictions have higher spread. Intuitively, methods that are inaccurate---and know they are inaccurate---can improve their scores by increasing the overall spread of their predictions, \ie, making them less confident. There is a trade off, however, because increasing the spread may also increase the expected Euclidean error of the forecast. So in order for the overall energy score to decrease, the expected spread of a forecast must increase at more than twice the rate of the expected error. Likewise, in order for a method to issue more confident forecasts (\ie, to issue forecasts with less spread), they must reduce average Euclidean error at double the rate of the spread in order to overall improve their energy scores.

We visualize how these two components interact to form the final energy scores for each method on \movebench{} in \cref{fig:es_breakdown}.
We see that methods often differ more in their expected Euclidean error than in their final energy scores (this is particularly noticeable on the temporal split); less accurate methods often issue more diffuse (higher spread) predictions, such that probabilistically their forecasts remain of similar quality in expectation. 
Across all timescales for both test sets, \method{} issues more accurate (lower Euclidean error) and tighter (less spread) predictions than competing methods. 

Notice that, on average, every method's expected Euclidean error is actually worse than the ``don't move'' baseline. This corroborates the result from \citet{kay2026movebenchbenchmarkglobalscalewildlife} that emphasizes why it is important to evaluate probabilistic predictions with a proper scoring rule \citep{gneiting2007strictly}. Expected Euclidean error is not proper, \ie, it is not minimized by methods that predict the true underlying probability distributions governing animal movement. Instead, just as the mean of a distribution minimizes expected squared error, the geometric median minimizes expected Euclidean error~\citep{dodge1999multivariate}. 
Thus, minimizing this term alone favors predictions that concentrate all probability mass at the geometric median of the true distribution, rather than representing the full distribution of possible outcomes. This is particularly problematic when several modes of future movement are possible, as it can favor a prediction that lies between the modes, even if that location itself is unlikely.
From \cref{fig:es_breakdown} we can deduce that the forecast origin is near to the geometric median overall, so predicting ``don't move'' results in low expected Euclidean error even though it is not a ``good'' forecast. Proper scoring rules address this problem directly in expectation for forecasting tasks~\citep{gneiting2007probabilistic}.

\subsection{Movement scenario analysis}
\label{app:scenarios}
Here we perform additional analysis stratified by common movement scenarios in order to further break down \method's performance on predictions that may have particular relevance for ecology and conservation.
We identify five such scenarios that are identifiable in \movebench{} using heuristics applied to the ground truth trajectories, described below. As discussed in \cref{sec:discussion}, these should not be interpreted as ecological conclusions without further analysis; rather, they provide a means of stratifying test cases into different prediction archetypes, which can be helpful for diagnosing failure modes and making further methodological progress.

The scenarios we identify are:

\begin{enumerate}
    \item \textbf{Revisitation.} An animal returning to a location they have visited before,  which may have ecological relevance, such as watering holes or nests~\citep{bracis2018revisitation}. We define these cases in \movebench{} as those with a movement that moves away from the current location and ends near a past location, defined as follows. ``Moving away'' means a movement with step length $\ge 0.5\times$ the animals mean movement distance. ``Near'' a past location is defined as within $0.1\times$ the animal's mean movement distance of that location. ``Past location'' is defined as a place the animal was observed at least 1.5 hours in the past.
    \item \textbf{Arrival.} We define an animal arriving at a site as a long step (representing a period of travel) followed by a short step (representing a period of stationarity at the site)~\citep{van2016movement}. We identify these cases with the same definition as the long$\rightarrow$short case in \cref{fig:transitions}. 
    \item \textbf{Departure.} We define an animal as departing from a site when it has taken several short steps in a local area followed by a long step away from that area. We identify cases when the four latest observed positions lie within $0.1\times$ the animal's mean movement distance of the current position, and the next step has length greater the animal's mean movement distance. 
    \item \textbf{Continuation.} We define continuation as an animal continuing directional travel for several steps. We identify cases when the last three steps, as well as the current step, are at least $0.25\times$ the animal's mean movement distance, and the bearings of each successive step have cosine similarity $\ge 0.8$.
    \item \textbf{Residence.} We define residence as an animal being in a local area for an extended period of time. We identify cases when the four most recent steps are within $0.1\times$ the mean movement distance of the current location, as is the next step.
\end{enumerate}

\begin{figure}
    \centering
    \includegraphics[width=\linewidth]{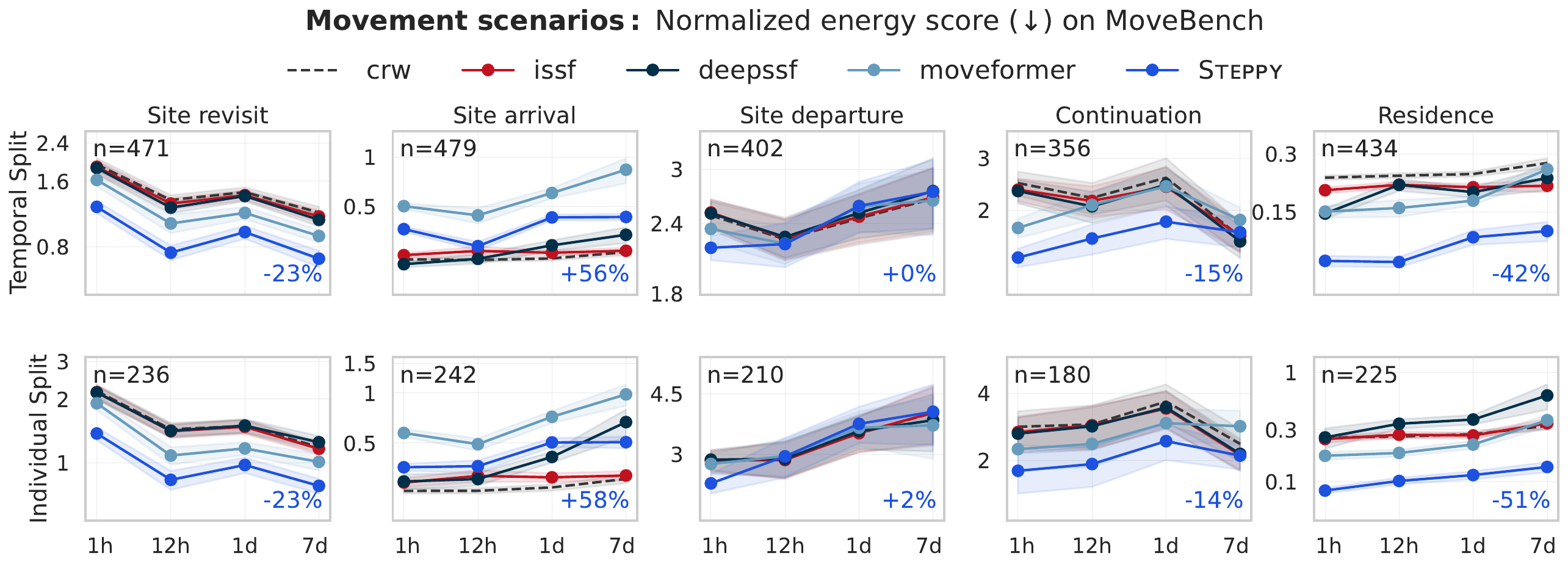}
    \caption{Forecasting performance broken down by common movement scenarios described in \cref{app:scenarios}: revisitation (returning to a site an animal has visited before); arrival (arriving at a site after a period of travel); departure (leaving a site after a period of stationarity); continuation (maintaining velocity for several subsequent movements, \eg while traveling); and residence (staying in a small local area for an extended period of time). \method{} improves performance over other methods most notably on residence, revisitation, and continuation cases, while underperforming on arrival cases. Percentages indicate \method{}'s relative change in energy score compared to the best-possible model at each forecast horizon for each scenario. Recall that lower scores are better, so reductions in energy score correspond to improvements.}
    \label{fig:scenarios}
\end{figure}

We compute energy scores of all methods on the prediction cases comprising these scenarios and report results in \cref{fig:scenarios}. We see that of these scenarios, \method{} performs the best compared to other methods in residence and revisitation cases, followed by continuation cases, illustrating the utility of its contextual reasoning based on recent locations (notice that MoveFormer, the only other method with recent movement context, is second-best in these cases). In contrast, both \method{} and MoveFormer are worse than deepSSF and iSSF on arrival cases, where there is a change point in movement dynamics (changing from long step(s) to a short step). This points to opportunities for future work to address these scenarios while maintaining strong predictive performance in residence, revisitation, and continuation cases. We provide qualitative examples of all methods' predictions on all scenarios in \cref{app:qual2}.

\section{Additional qualitative results}

In this section we show qualitative prediction examples from all methods. We first include randomly-selected examples from both \movebench{} test sets (\cref{app:qual1}). We then include examples that are representative of the scenarios with relevance to ecology and conservation described in \cref{app:scenarios} (\cref{app:qual2}).

All maps display Landsat RGB satellite imagery~\cite{williams2006landsat} and JRC surface water~\cite{pekel2016high} overlaid on Copernicus DEM elevation~\cite{copernicusDEM}. Note that there are sometimes artifacts from missing Landsat data at the forecast origin time and location. The forecast origin is displayed as a black circle, and the target destination as a red x. The 8 most recent observations are visualized to provide additional recent-trajectory context.

\vspace{-5pt}
\subsection{By taxonomic and range group}
\label{app:qual1}
\vspace{-5pt}

In this section we show qualitative prediction results from all methods on randomly-selected examples from both \movebench{} test sets at the four evaluated prediction horizons $\{  1 \text{ hour}, 12 \text{ hours}, 1 \text{ day}, 7  \text{ days}\}$, grouped by the same five taxonomic and range groups in \cref{fig:mainresults}.

\begin{itemize}
    \item \cref{birds_lt}: Birds $<$ 650km 
    \item \cref{birds_gt}: Birds $>$ 650km 
    \item \cref{mammals_lt}: Mammals $<$ 25km
    \item \cref{mammals_gt}: Mammals $>$ 25km 
    \item \cref{marine}: Marine
    \item \cref{reptiles}: Terrestrial reptiles
\end{itemize}

\clearpage

\subsubsection{Birds $<$ 650 km}
\label{birds_lt}

\begin{figure}[h!]
    \centering
    \includegraphics[width=0.96\linewidth]{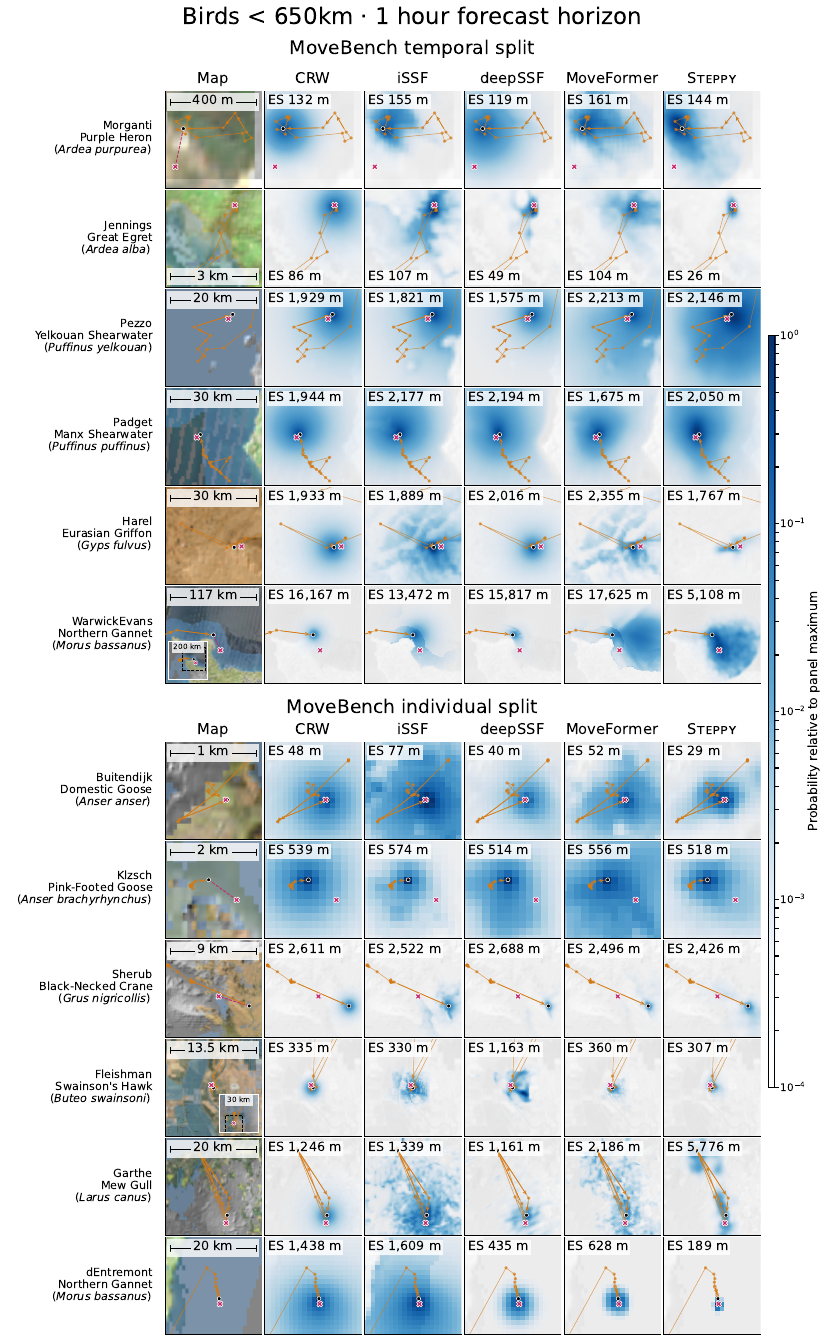}
    \label{fig:birds_lt650km_1h}
\end{figure}

\begin{figure}[h!]
    \centering
    \includegraphics[width=0.96\linewidth]{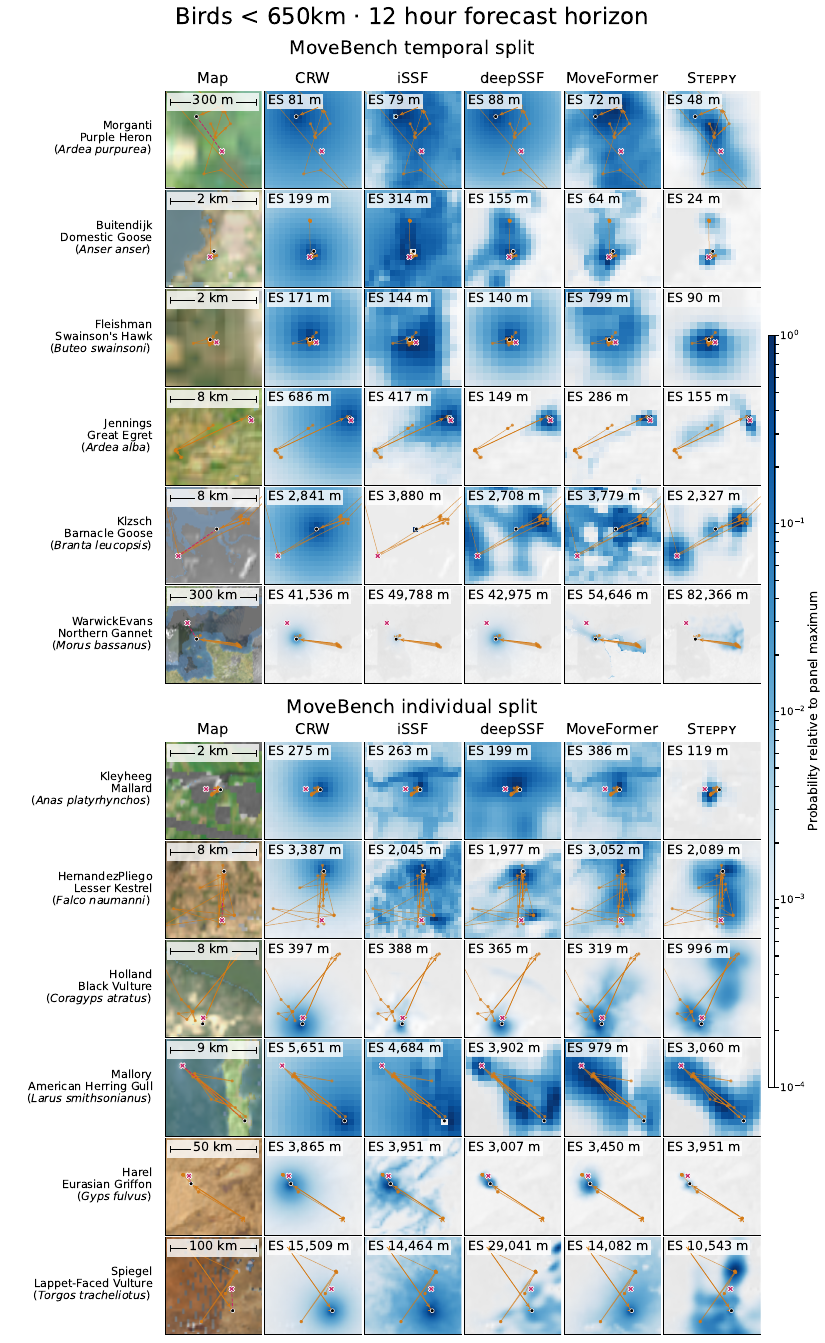}
    \label{fig:birds_lt650km_12h}
\end{figure}

\begin{figure}[h!]
    \centering
    \includegraphics[width=0.96\linewidth]{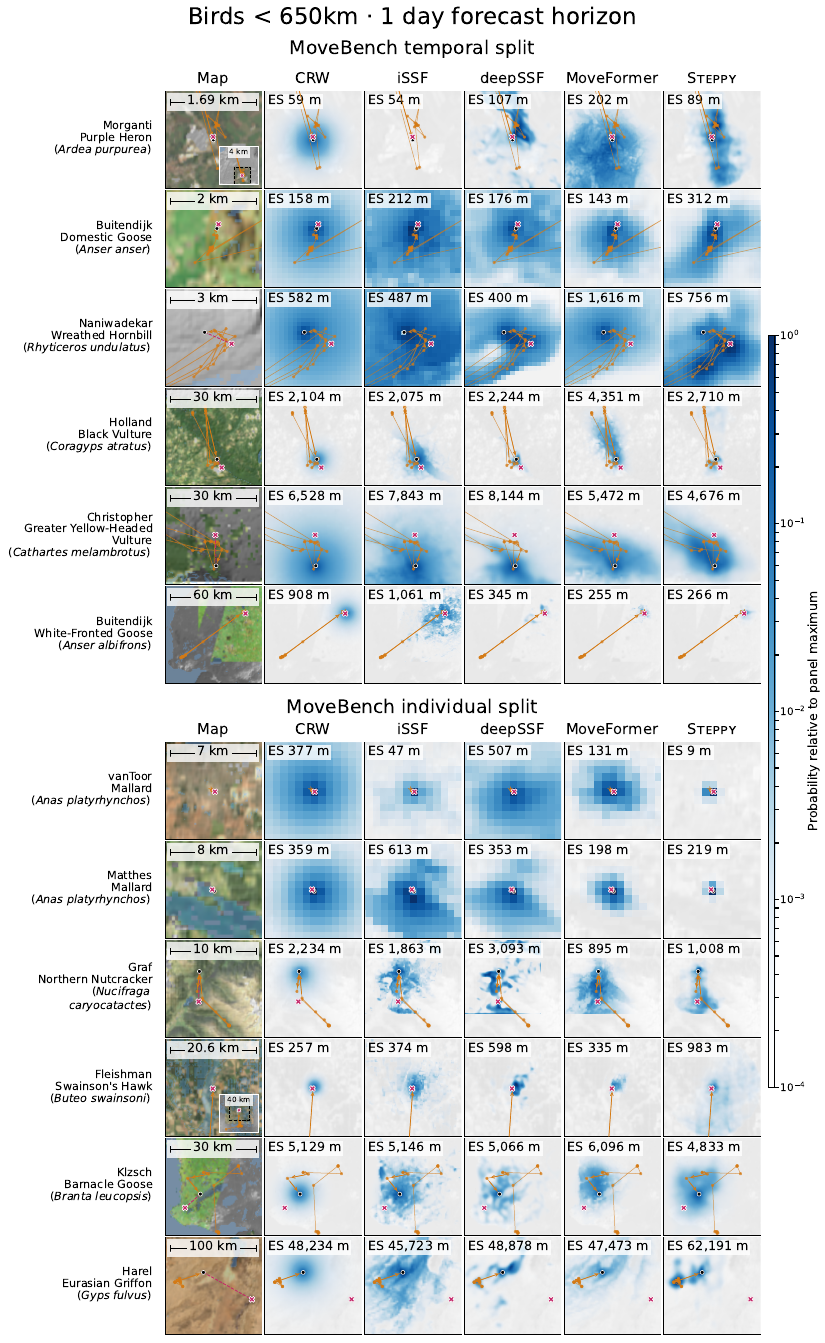}
    \label{fig:birds_lt650km_1d}
\end{figure}

\begin{figure}[h!]
    \centering
    \includegraphics[width=0.96\linewidth]{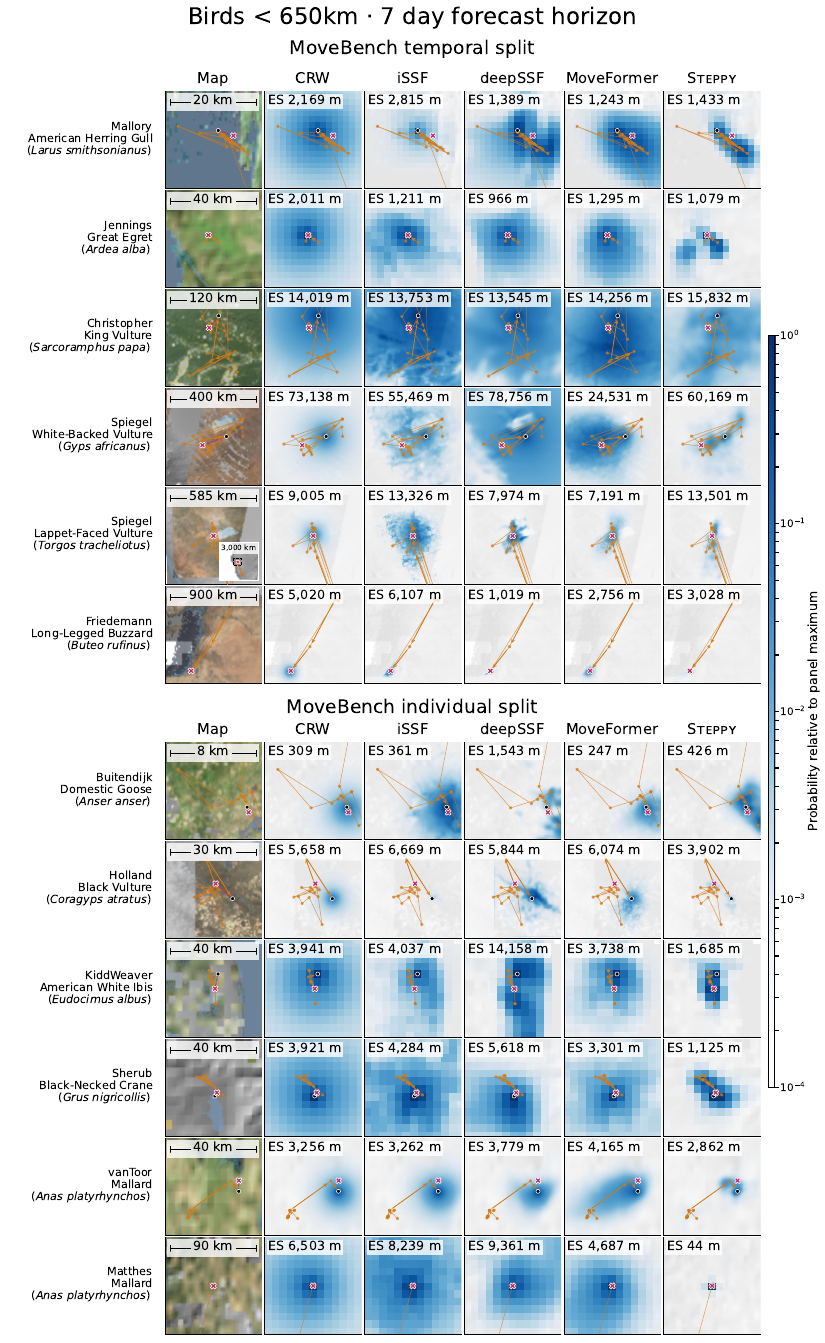}
    \label{fig:birds_lt650km_7d}
\end{figure}

\subsubsection{Birds $>$ 650 km}
\label{birds_gt}

\begin{figure}[h!]
    \centering
    \includegraphics[width=0.96\linewidth]{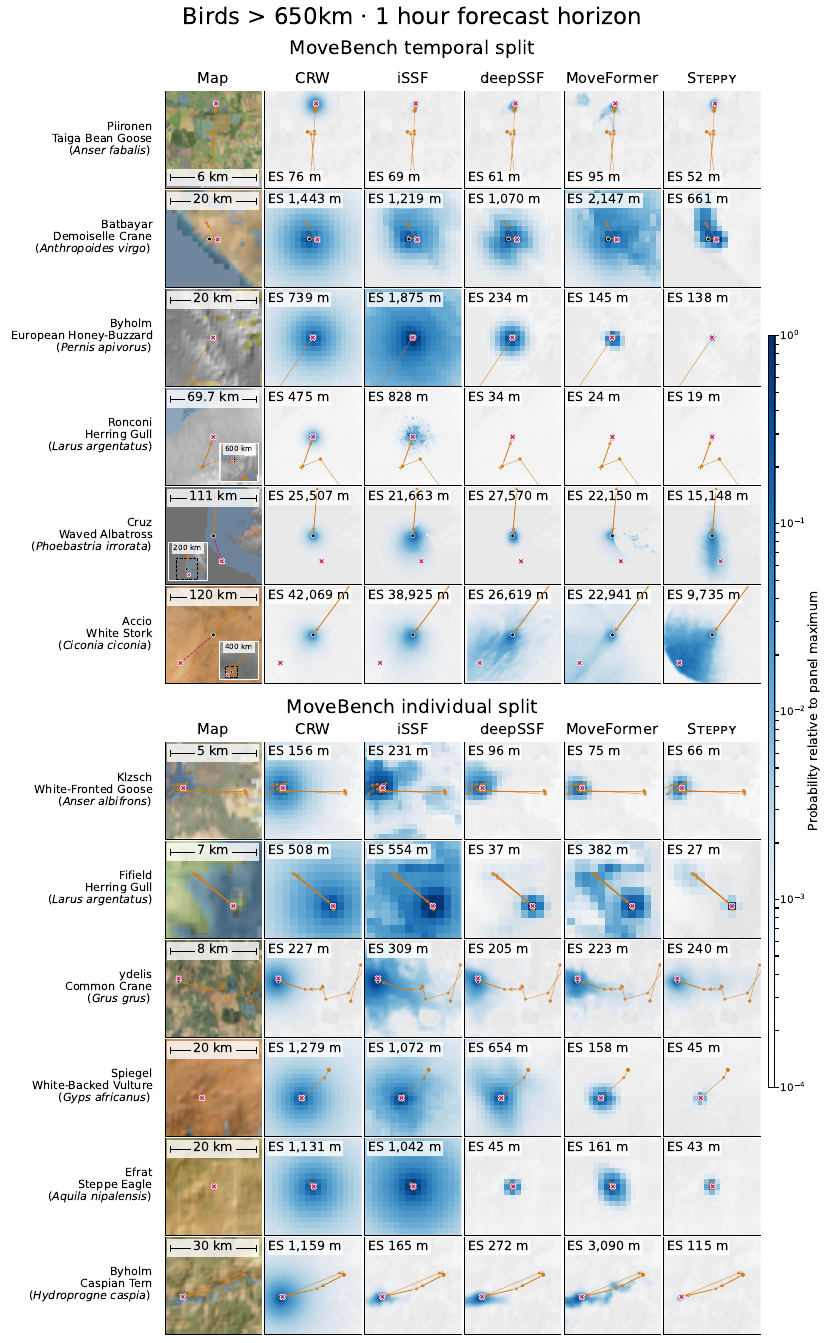}
    \label{fig:birds_gt650km_1h}
\end{figure}

\begin{figure}[h!]
    \centering
    \includegraphics[width=0.96\linewidth]{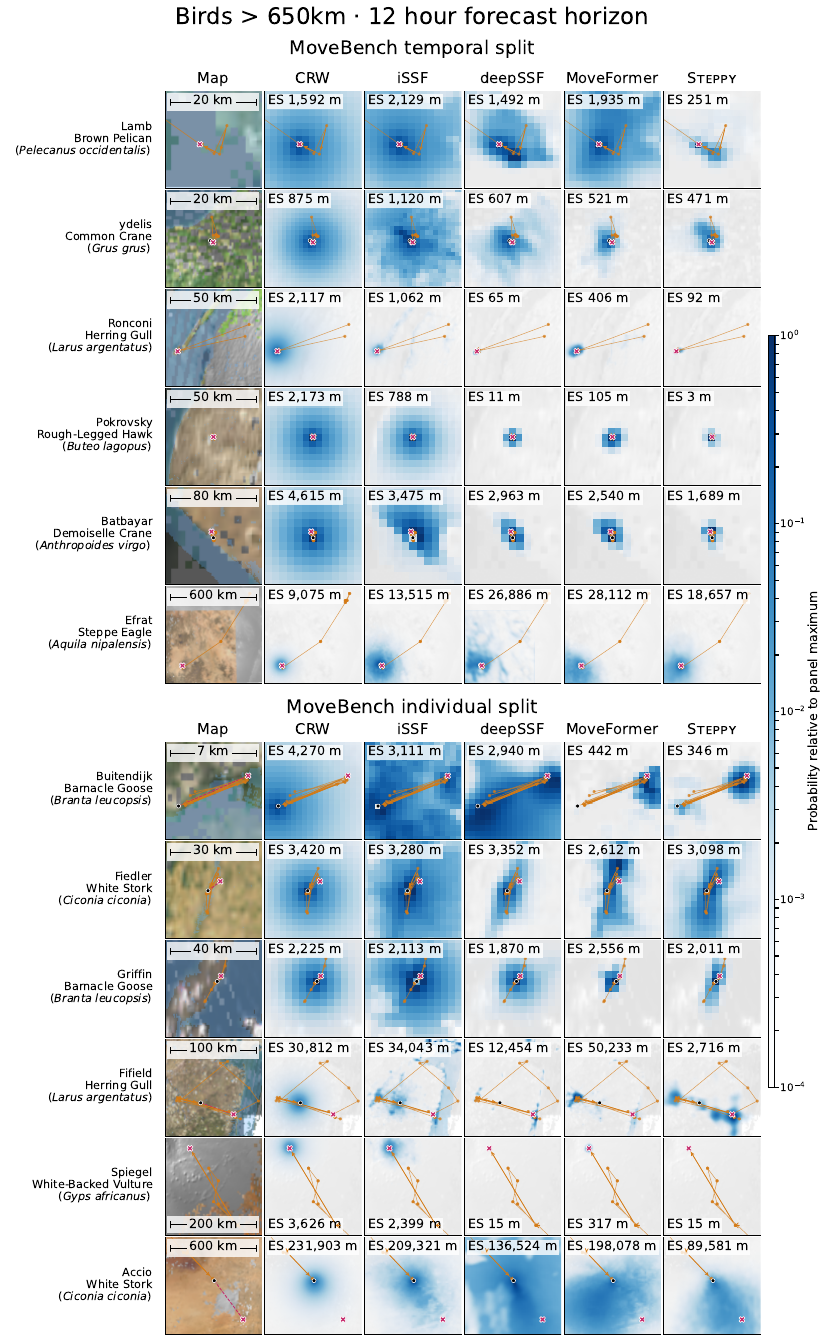}
    \label{fig:birds_gt650km_12h}
\end{figure}

\begin{figure}[h!]
    \centering
    \includegraphics[width=0.96\linewidth]{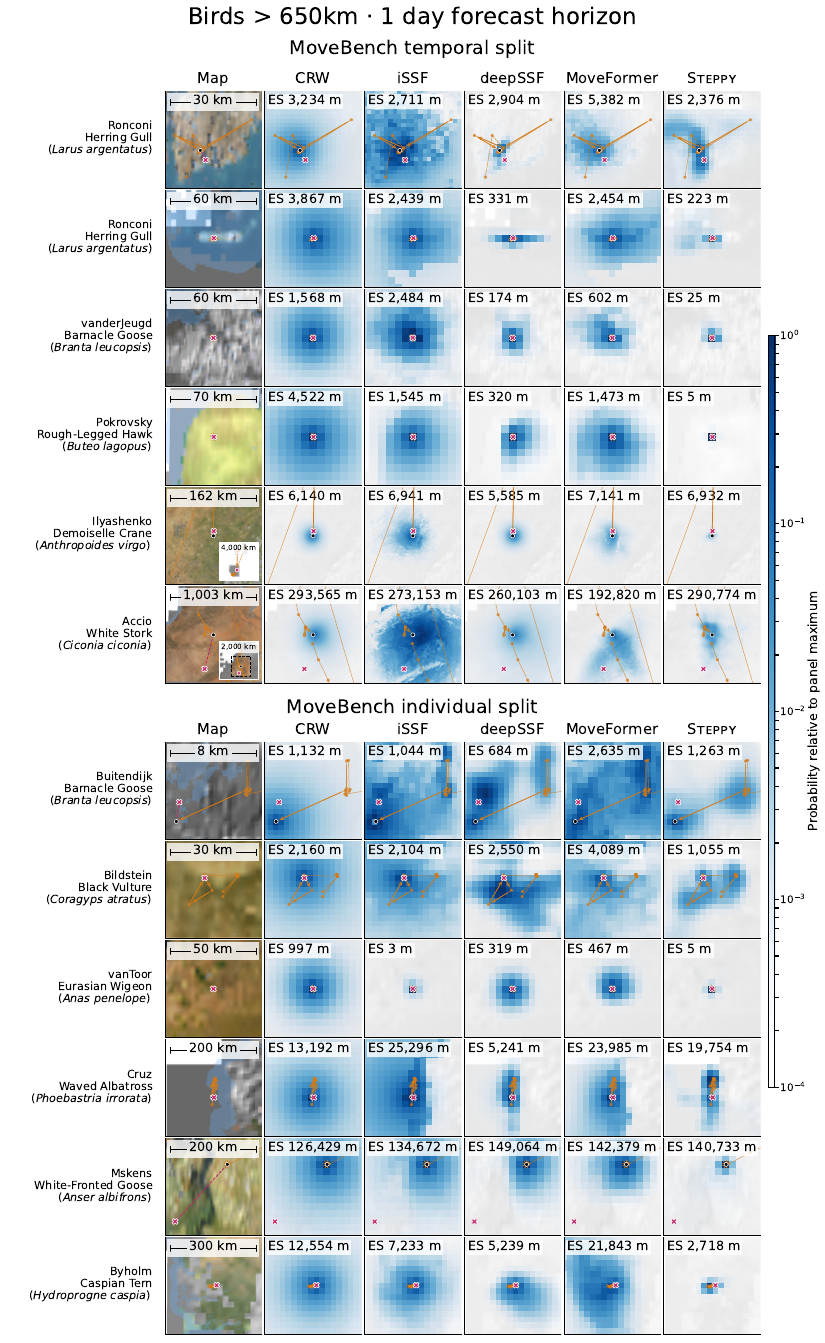}
    \label{fig:birds_gt650km_1d}
\end{figure}

\begin{figure}[h!]
    \centering
    \includegraphics[width=0.96\linewidth]{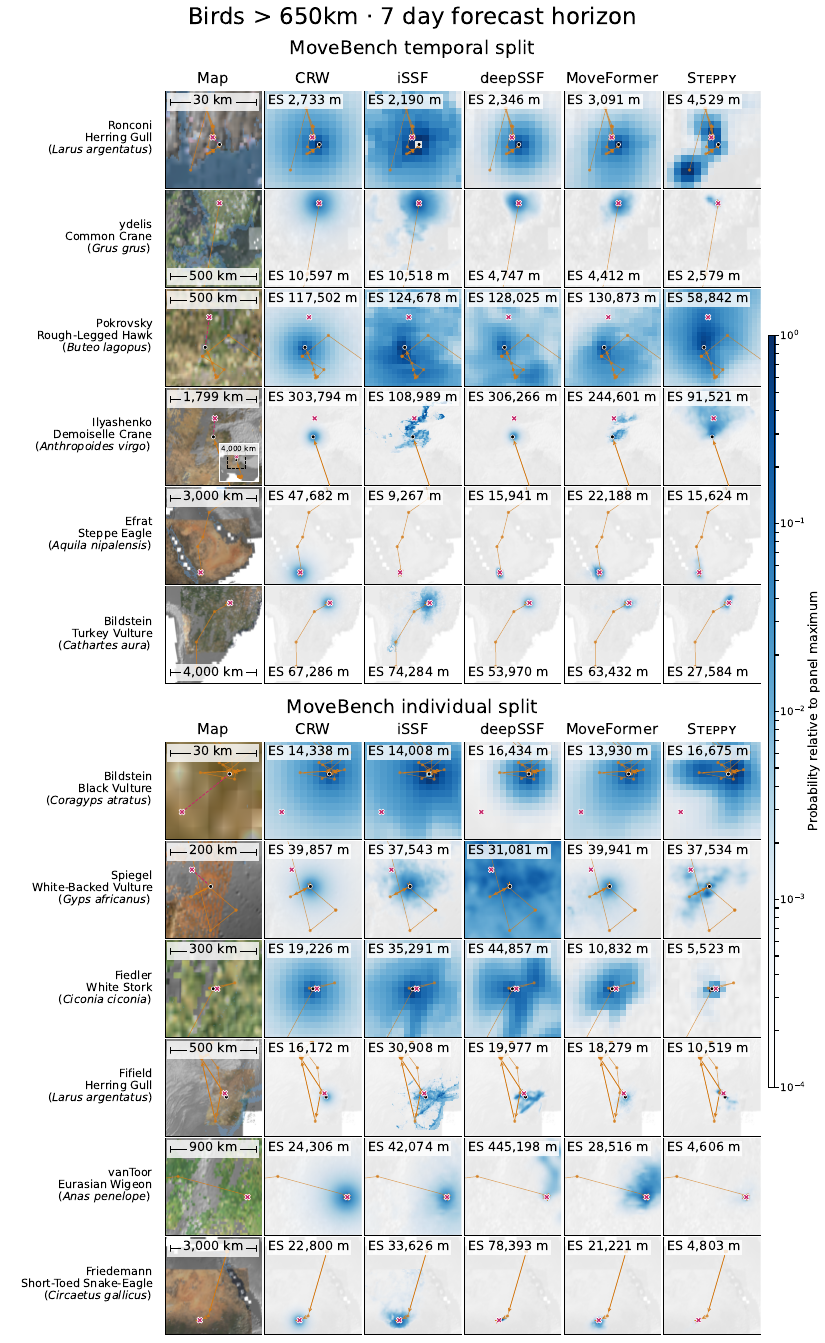}
    \label{fig:birds_gt650km_7d}
\end{figure}

\subsubsection{Mammals $<$ 25 km}
\label{mammals_lt}

\begin{figure}[h!]
    \centering
    \includegraphics[width=0.96\linewidth]{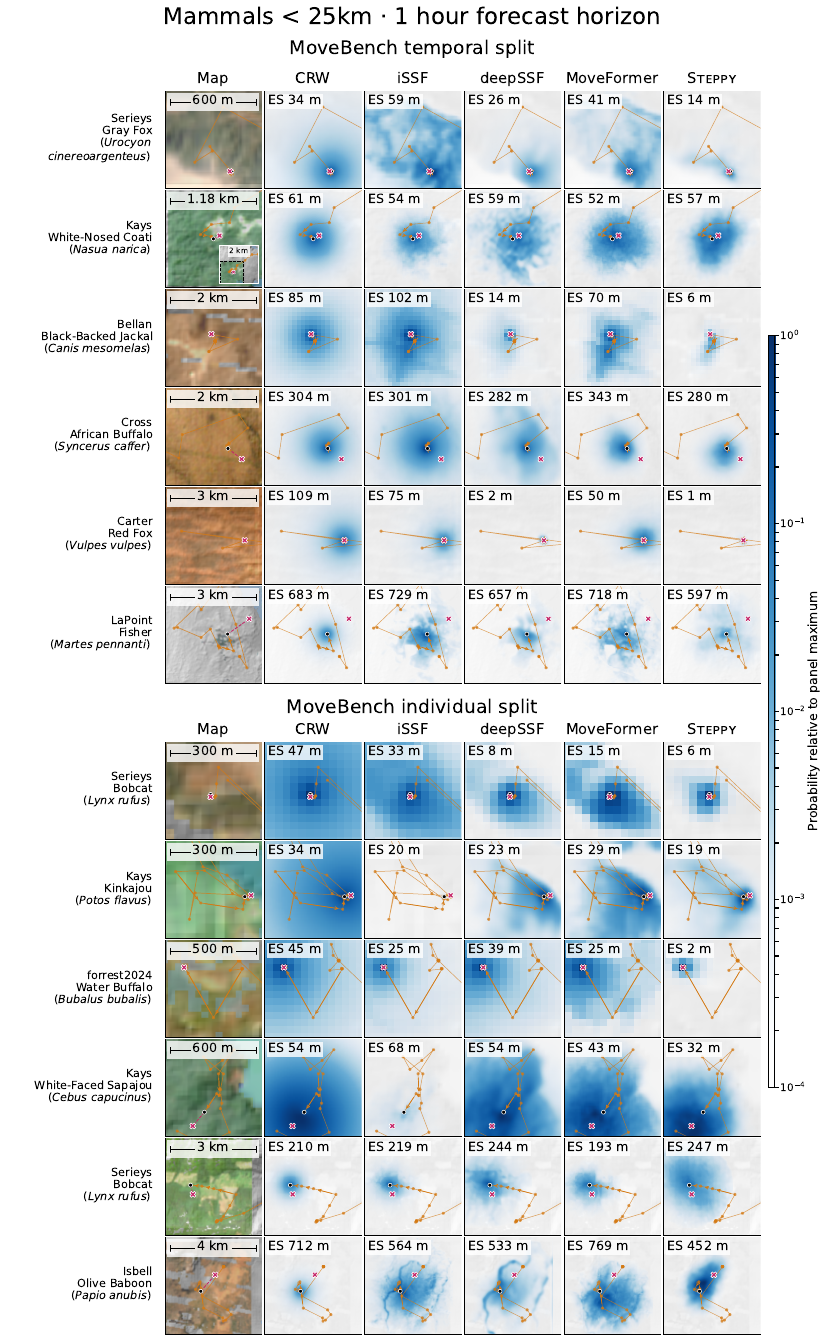}
    \label{fig:mammals_lt25km_1h}
\end{figure}

\begin{figure}[h!]
    \centering
    \includegraphics[width=0.96\linewidth]{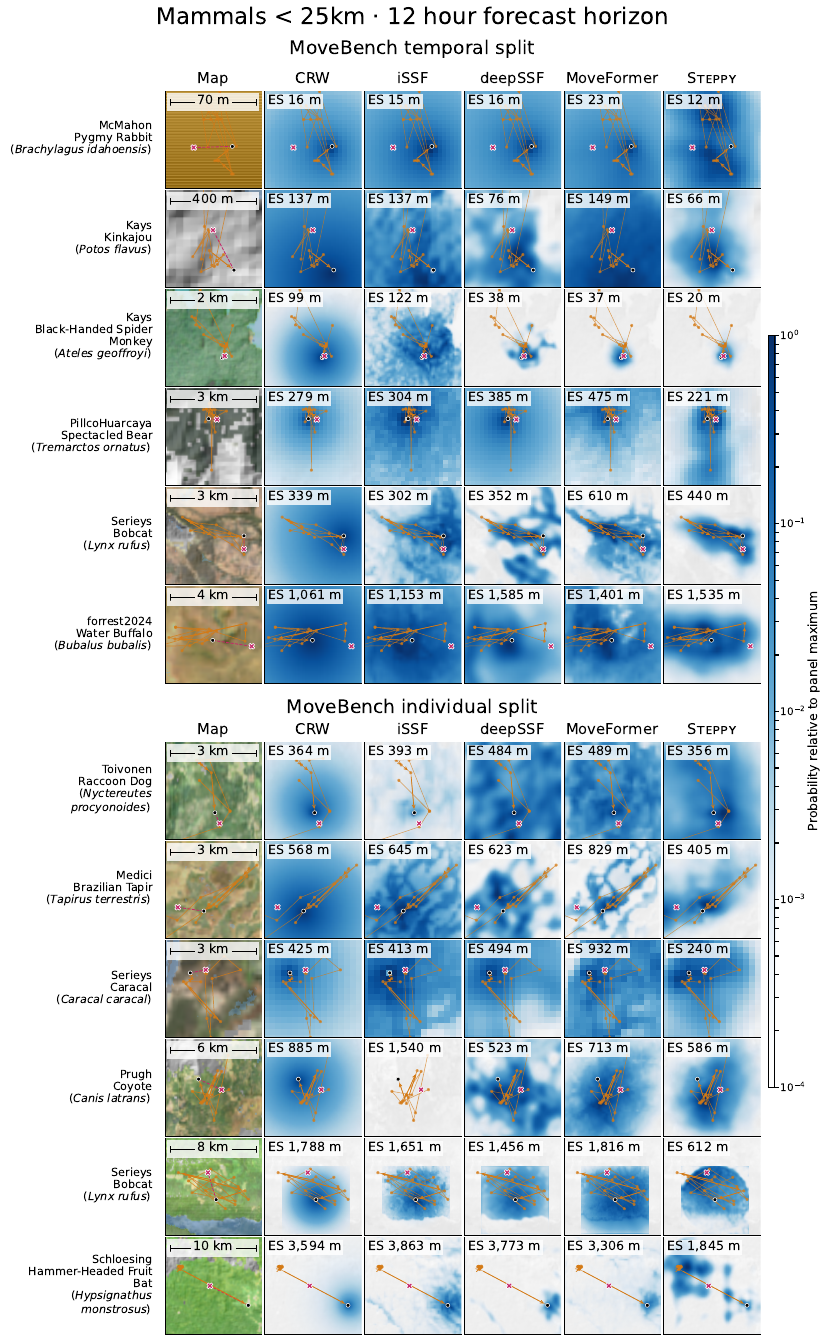}
    \label{fig:mammals_lt25km_12h}
\end{figure}

\begin{figure}[h!]
    \centering
    \includegraphics[width=0.96\linewidth]{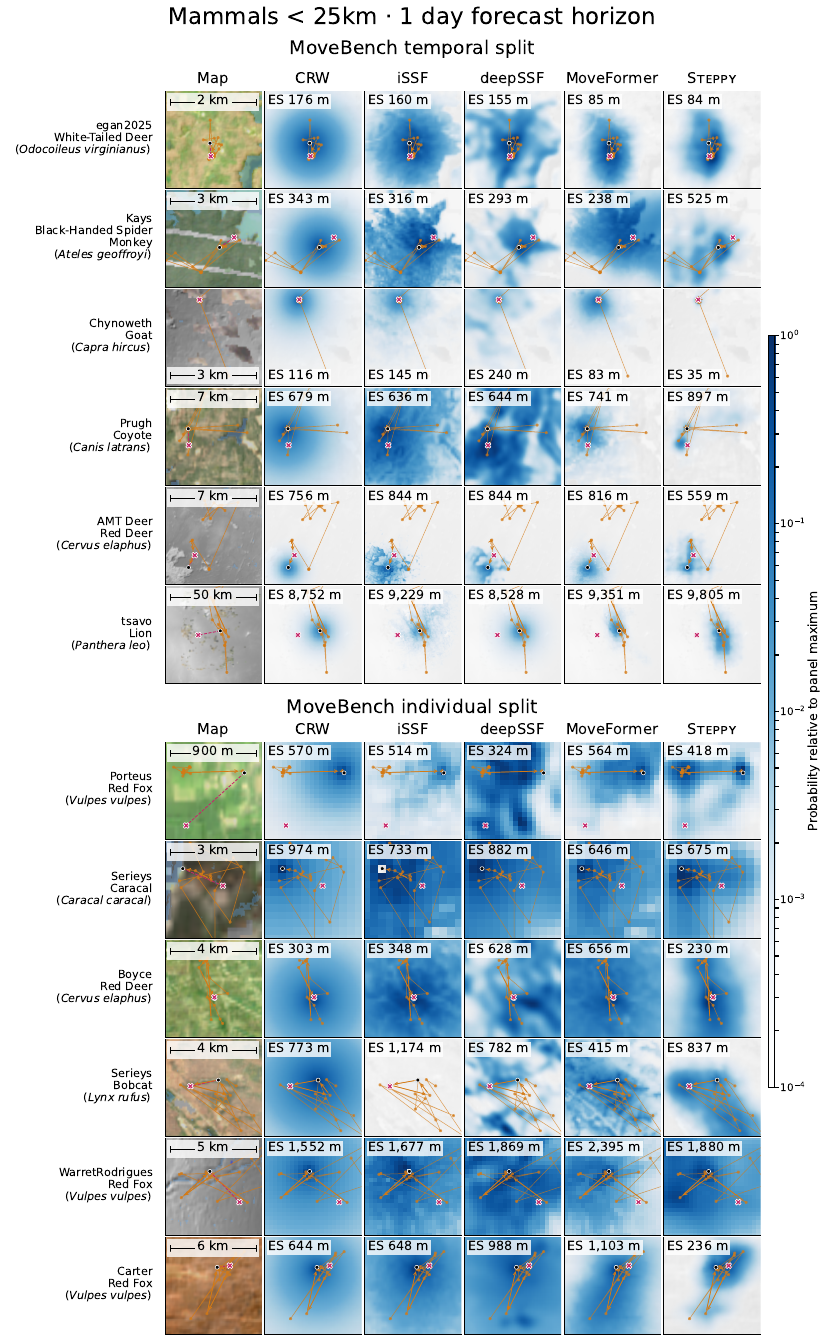}
    \label{fig:mammals_lt25km_1d}
\end{figure}

\begin{figure}[h!]
    \centering
    \includegraphics[width=0.96\linewidth]{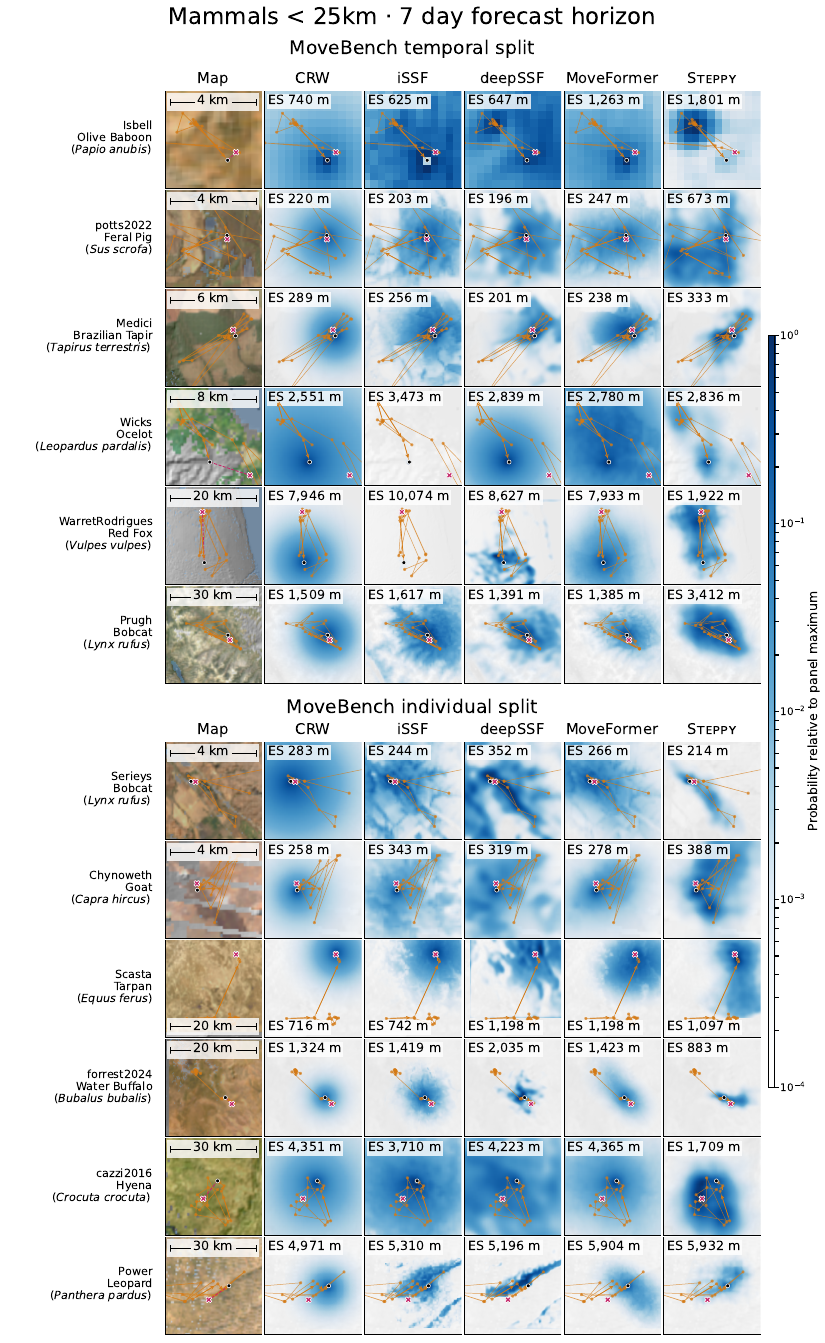}
    \label{fig:mammals_lt25km_7d}
\end{figure}

\subsubsection{Mammals $>$ 25 km}
\label{mammals_gt}

\begin{figure}[h!]
    \centering
    \includegraphics[width=0.96\linewidth]{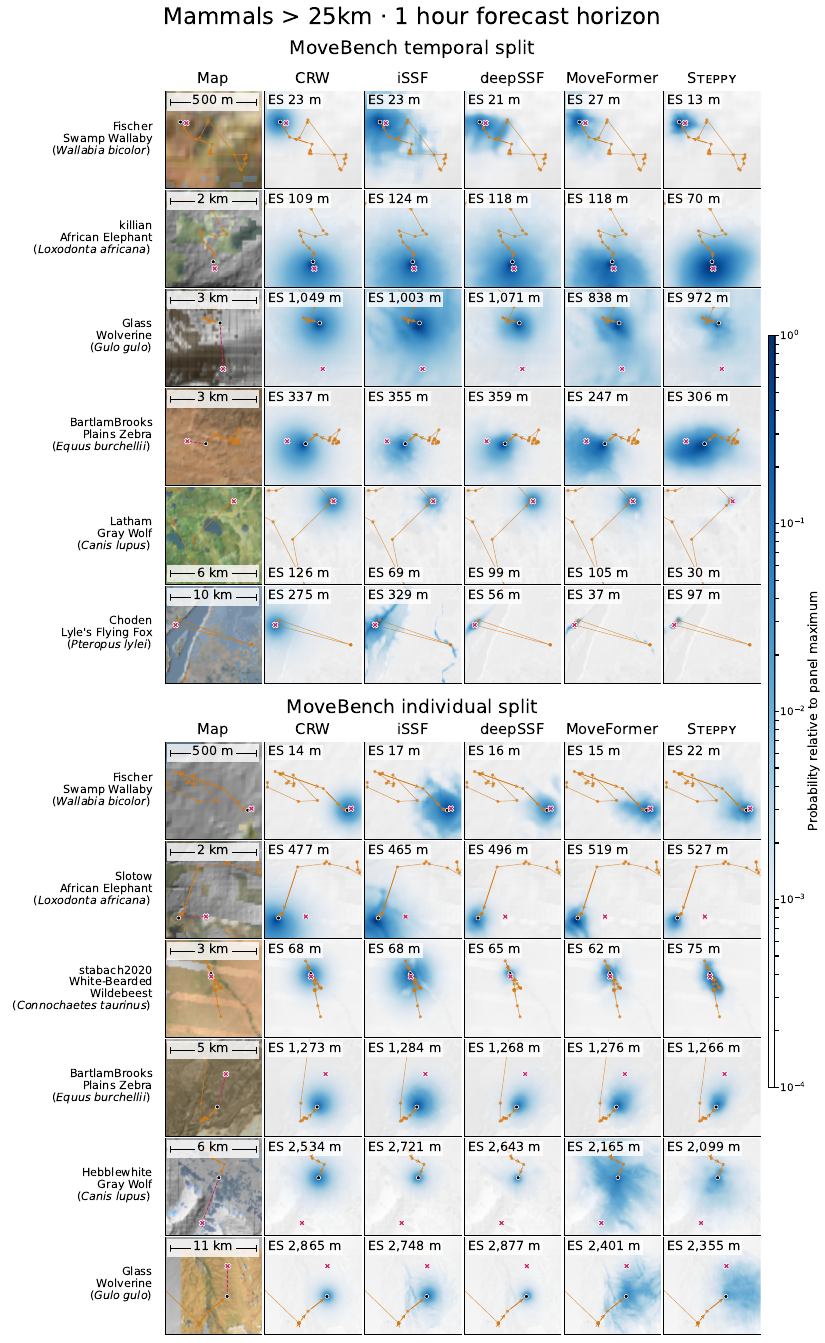}
    \label{fig:mammals_gt25km_1h}
\end{figure}

\begin{figure}[h!]
    \centering
    \includegraphics[width=0.96\linewidth]{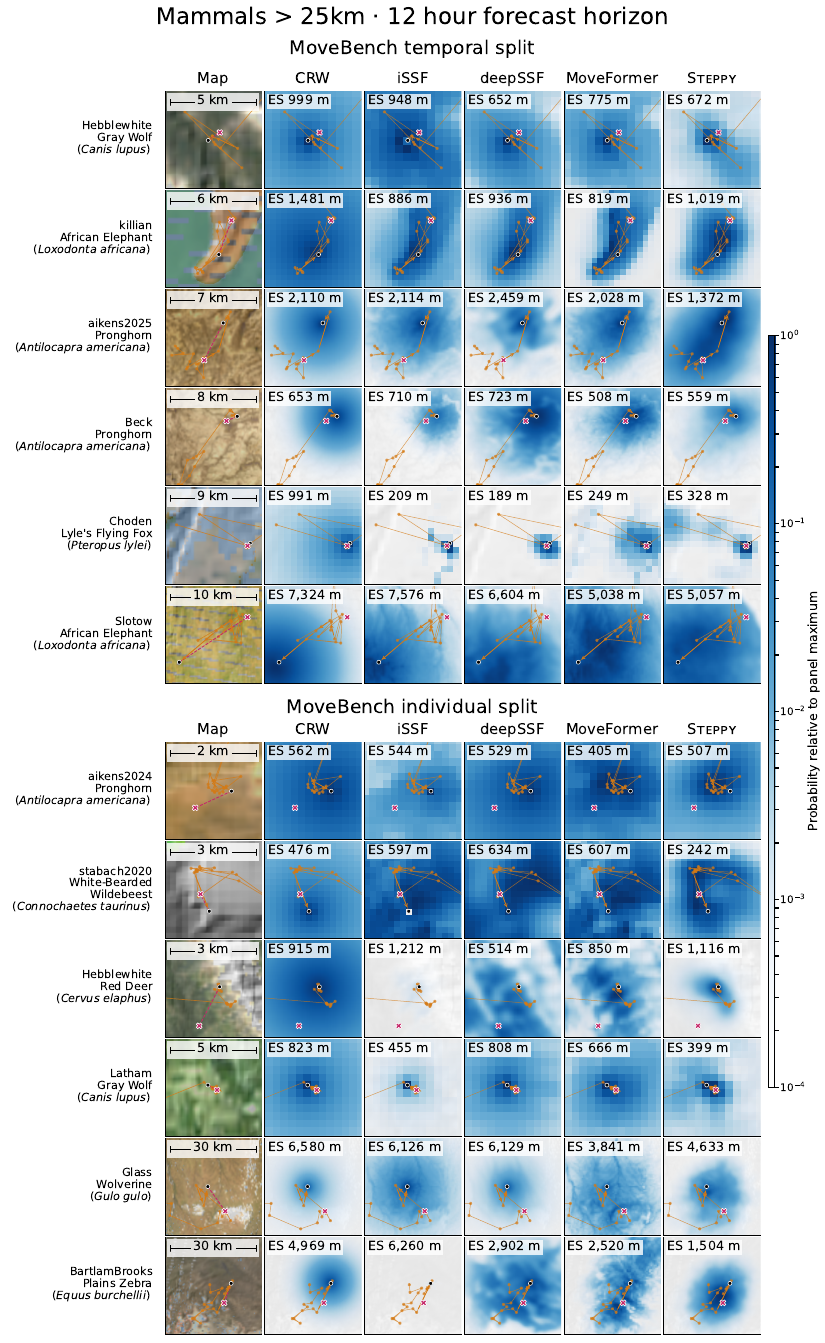}
    \label{fig:mammals_gt25km_12h}
\end{figure}

\begin{figure}[h!]
    \centering
    \includegraphics[width=0.96\linewidth]{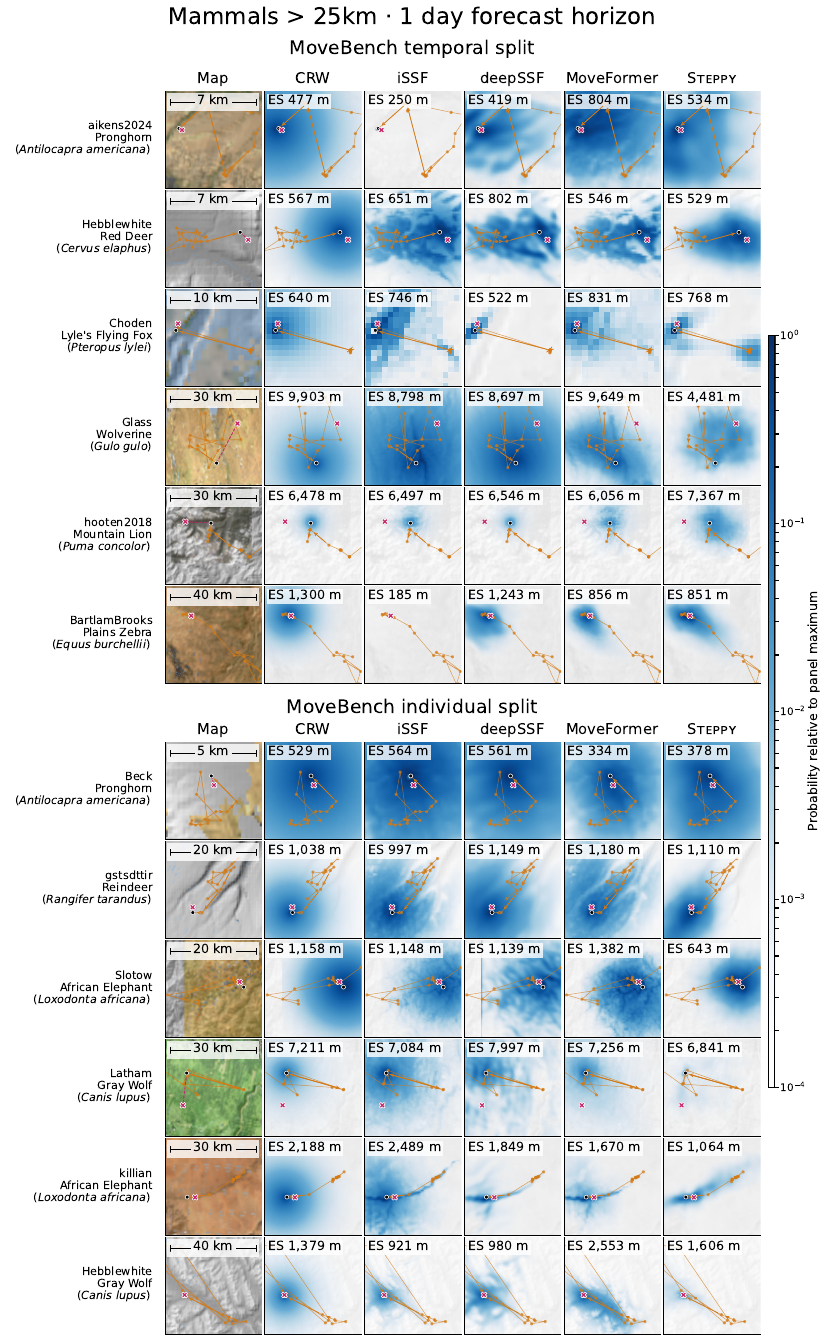}
    \label{fig:mammals_gt25km_1d}
\end{figure}

\begin{figure}[h!]
    \centering
    \includegraphics[width=0.96\linewidth]{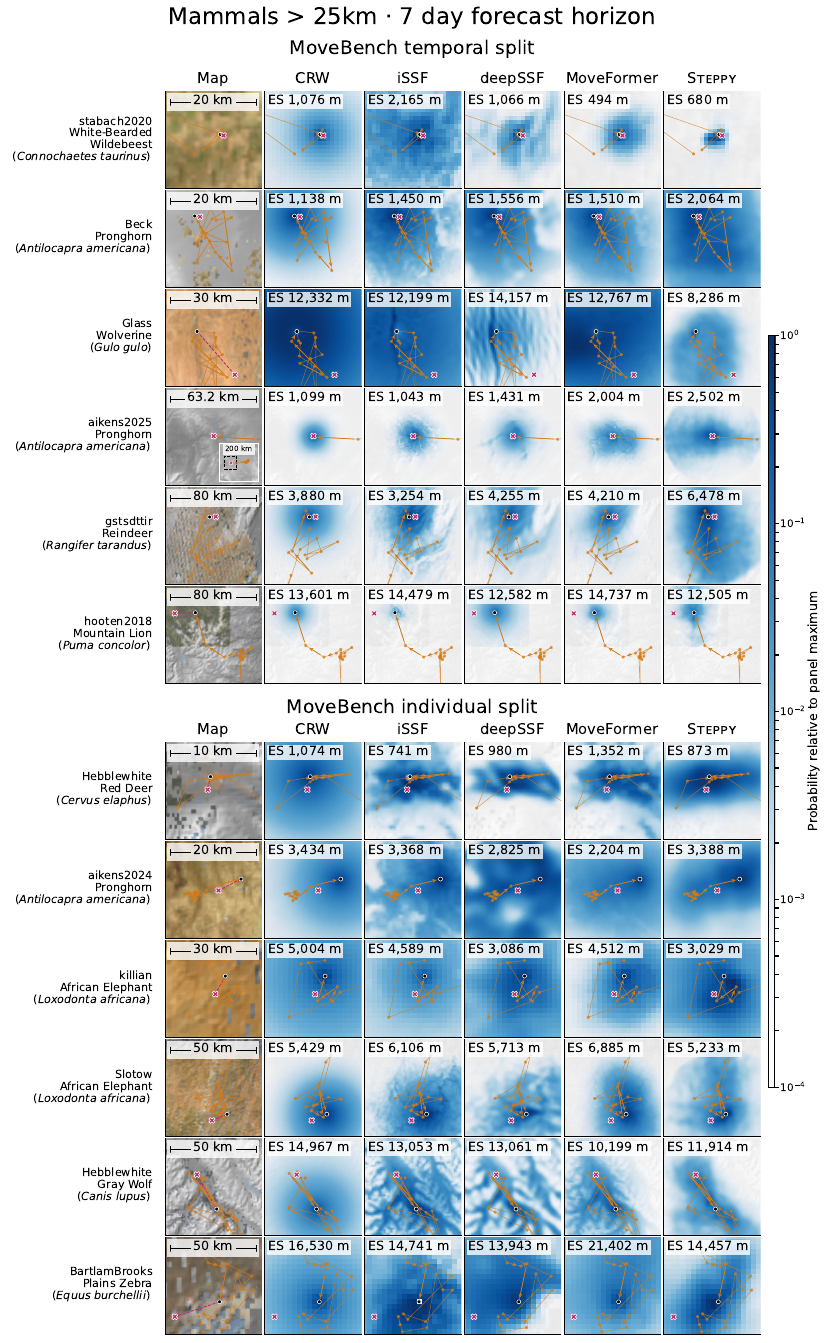}
    \label{fig:mammals_gt25km_7d}
\end{figure}

\subsubsection{Marine}
\label{marine}

\begin{figure}[h!]
    \centering
    \includegraphics[width=0.96\linewidth]{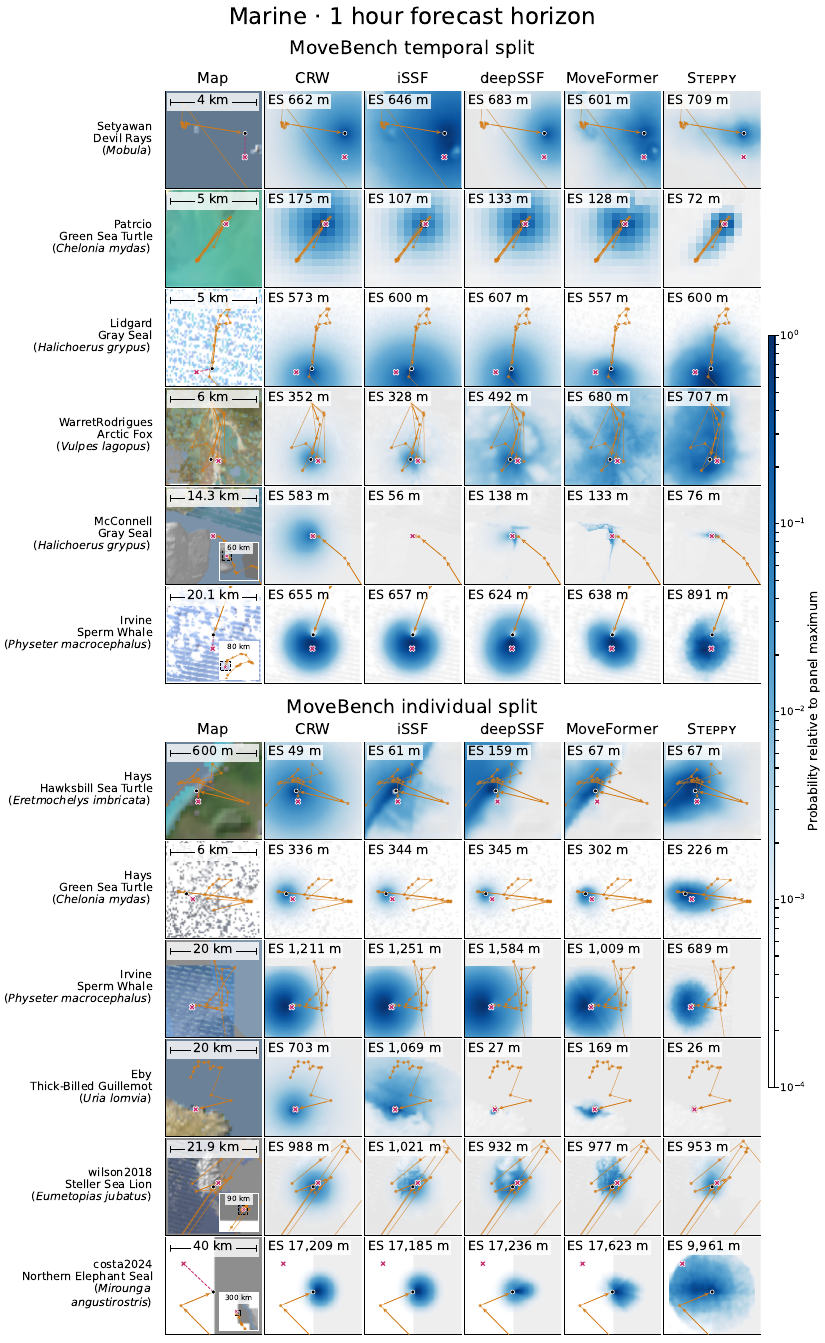}
    \label{fig:marine_1h}
\end{figure}

\begin{figure}[h!]
    \centering
    \includegraphics[width=0.96\linewidth]{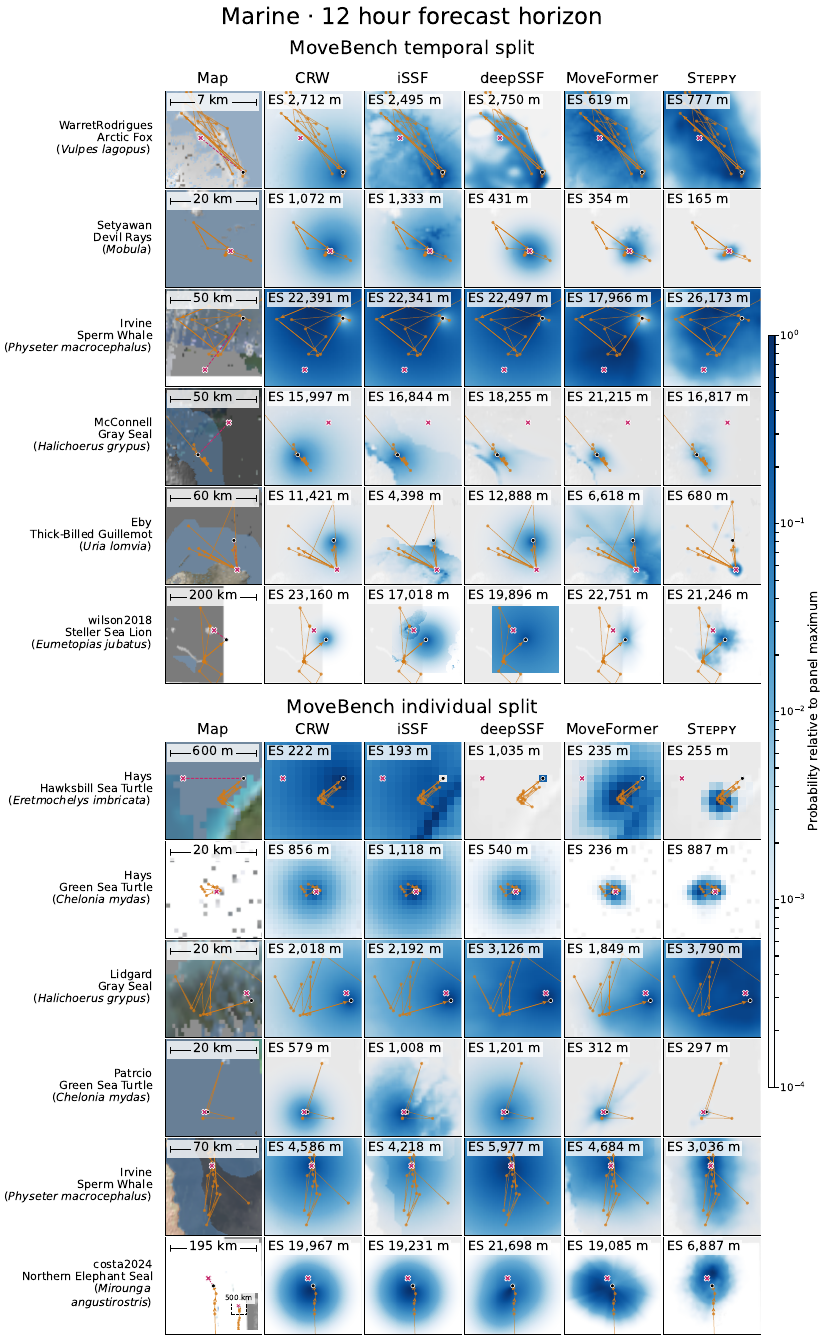}
    \label{fig:marine_12h}
\end{figure}

\begin{figure}[h!]
    \centering
    \includegraphics[width=0.96\linewidth]{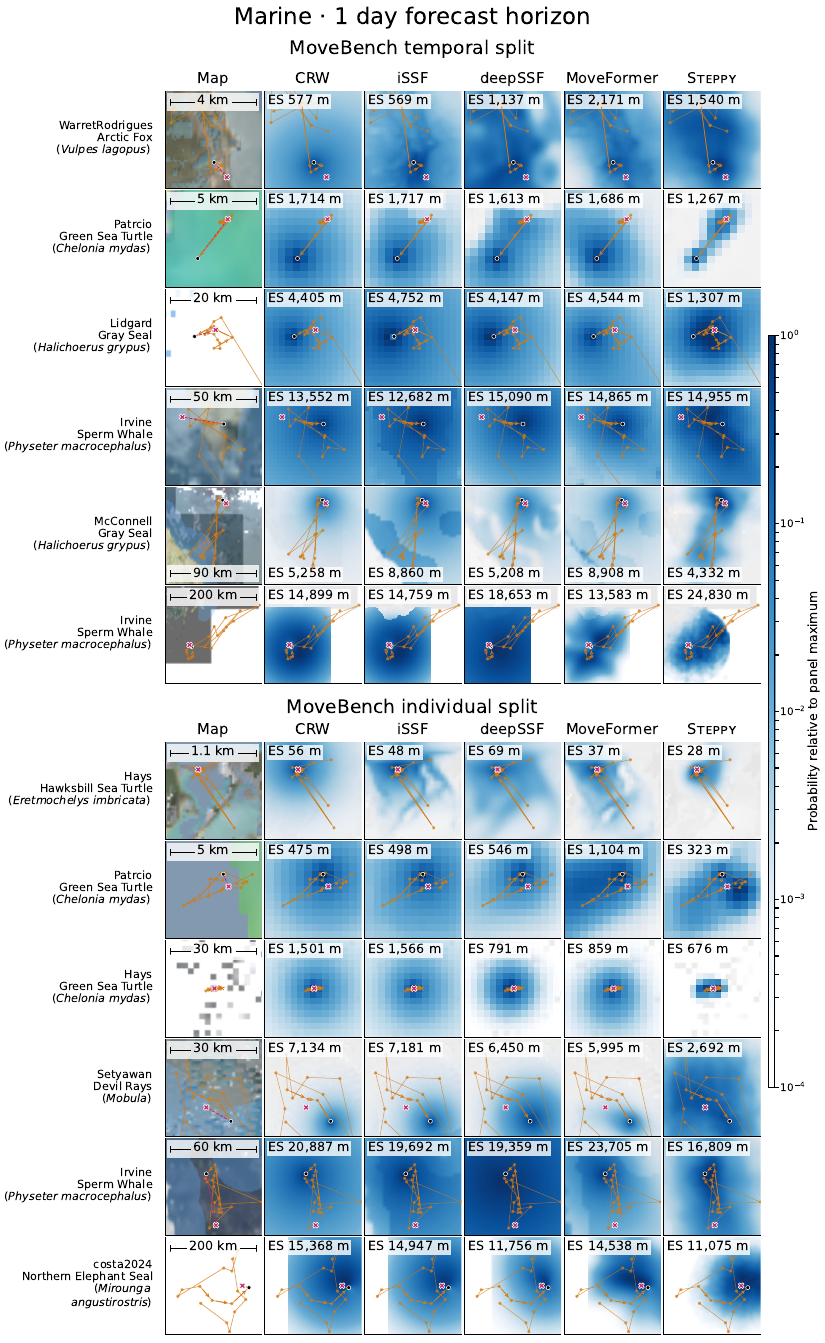}
    \label{fig:marine_1d}
\end{figure}

\begin{figure}[h!]
    \centering
    \includegraphics[width=0.96\linewidth]{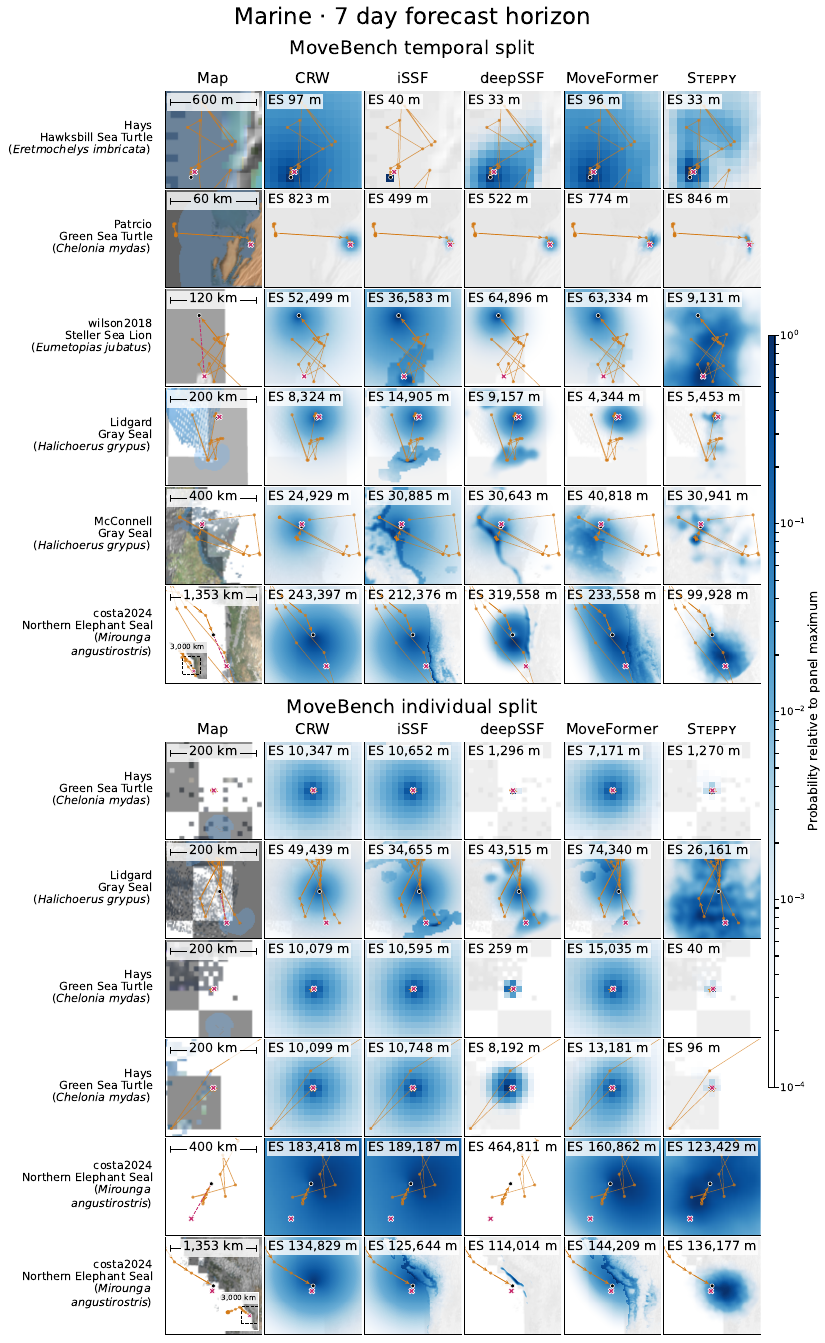}
    \label{fig:marine_7d}
\end{figure}

\subsubsection{Terrestrial reptiles}
\label{reptiles}
\begin{figure}[h!]
    \centering
    \includegraphics[width=0.96\linewidth]{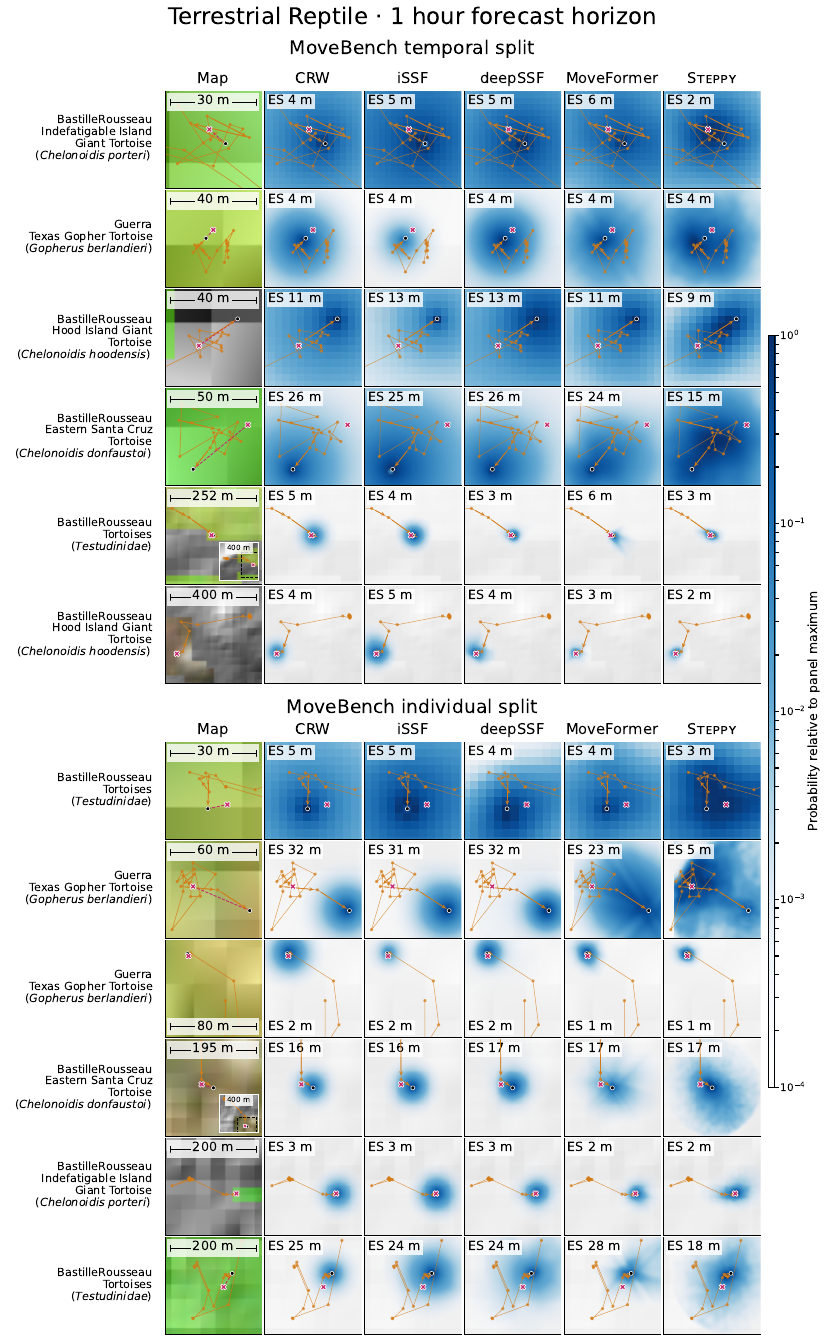}
    \label{fig:terrestrial_reptile_1h}
\end{figure}

\begin{figure}[h!]
    \centering
    \includegraphics[width=0.96\linewidth]{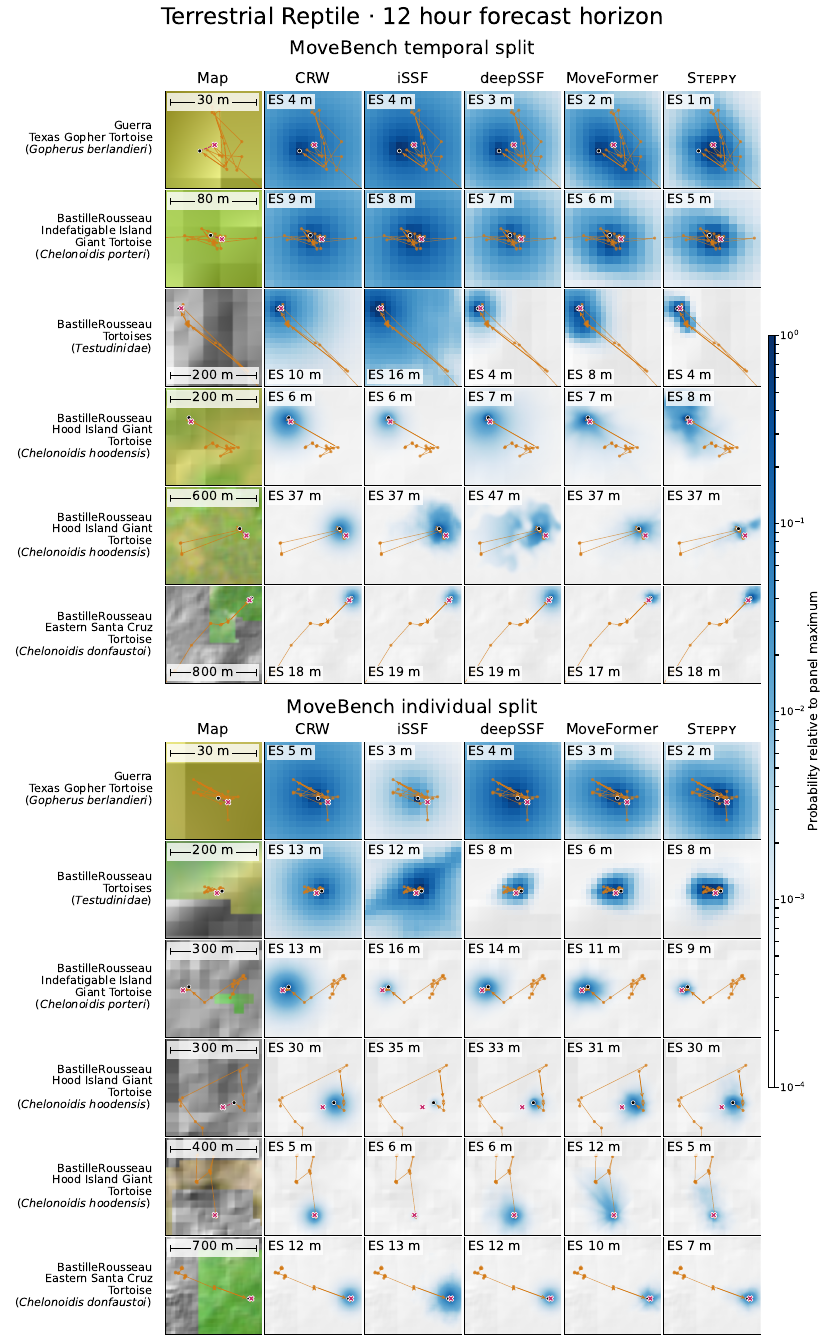}
    \label{fig:terrestrial_reptile_12h}
\end{figure}

\begin{figure}[h!]
    \centering
    \includegraphics[width=0.96\linewidth]{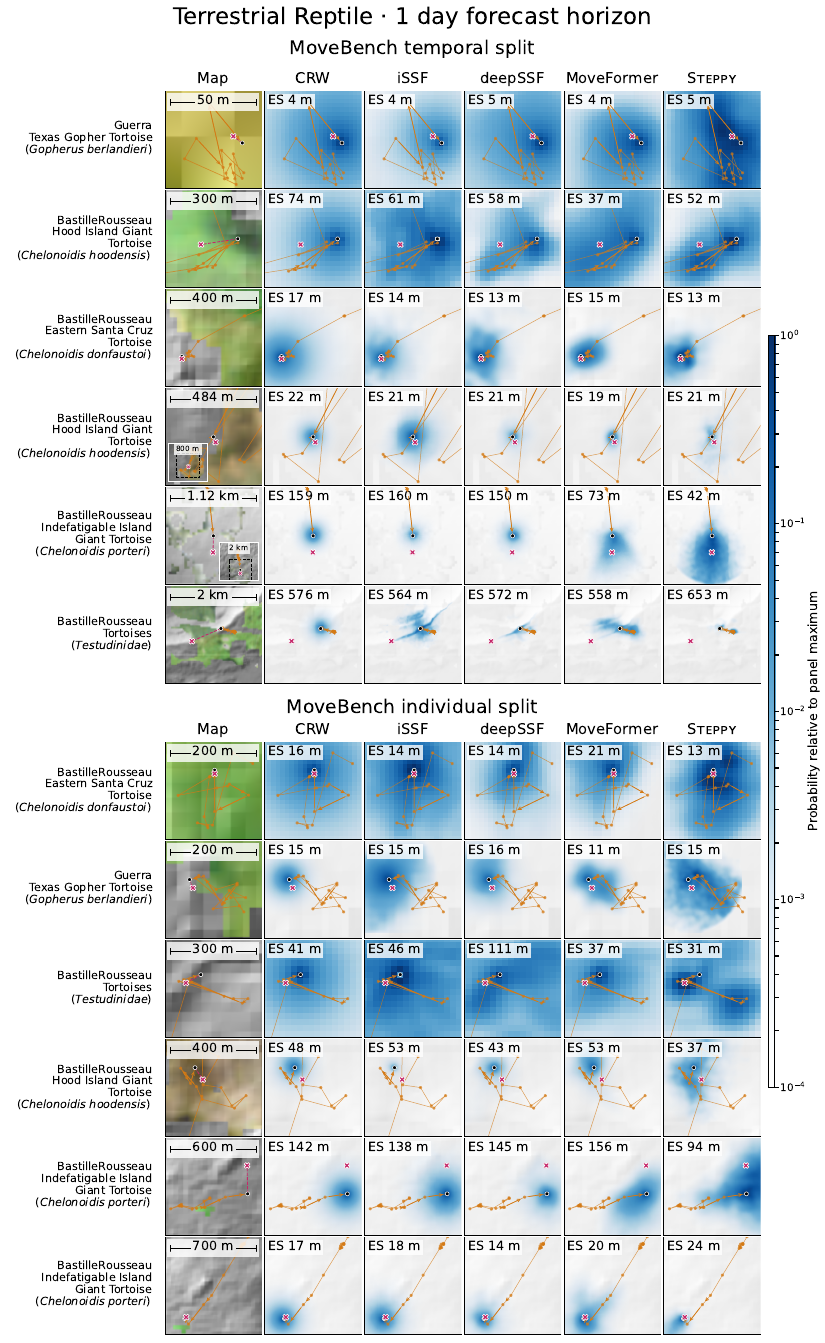}
    \label{fig:terrestrial_reptile_1d}
\end{figure}

\begin{figure}[h!]
    \centering
    \includegraphics[width=0.96\linewidth]{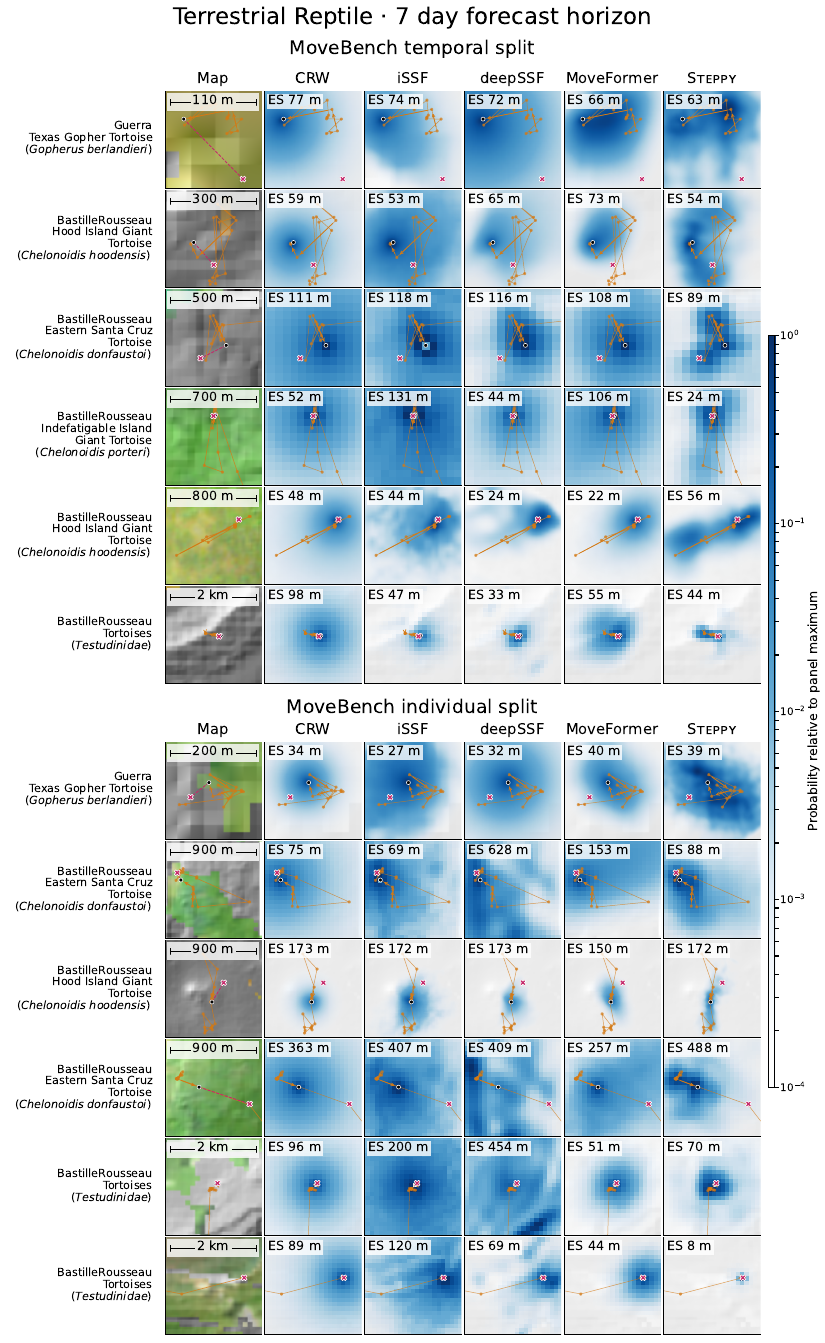}
    \label{fig:terrestrial_reptile_7d}
\end{figure}

\clearpage
\subsection{By movement scenario}
\label{app:qual2}

In this section we show qualitative results from the five movement scenarios described in \cref{app:scenarios}. Examples are randomly selected from all cases within each scenario and then sorted by spatial extent, smallest to largest. All other visualization details match \cref{app:qual1}.

\begin{itemize}
    \item \cref{revisit}.: Revisitation
    \item \cref{arrival}: Arrival
    \item \cref{departure}: Departure
    \item \cref{continuation}: Continuation
    \item \cref{residence}: Residence
\end{itemize}

\clearpage

\subsubsection{Revisitation}
\label{revisit}

\begin{figure}[h!]
    \centering
    \includegraphics[width=0.96\linewidth]{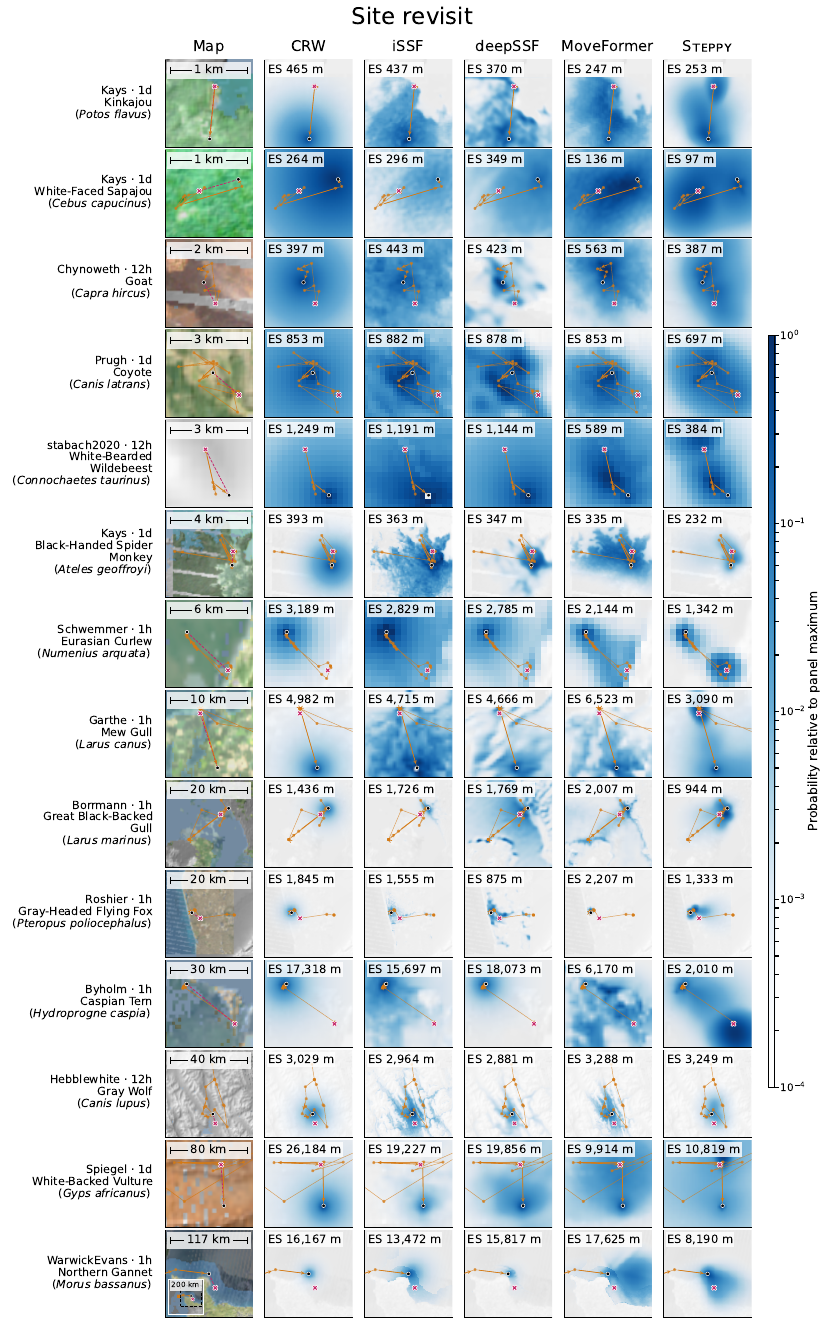}
    \label{fig:revisit}
\end{figure}

\subsubsection{Arrival}
\label{arrival}

\begin{figure}[h!]
    \centering
    \includegraphics[width=0.96\linewidth]{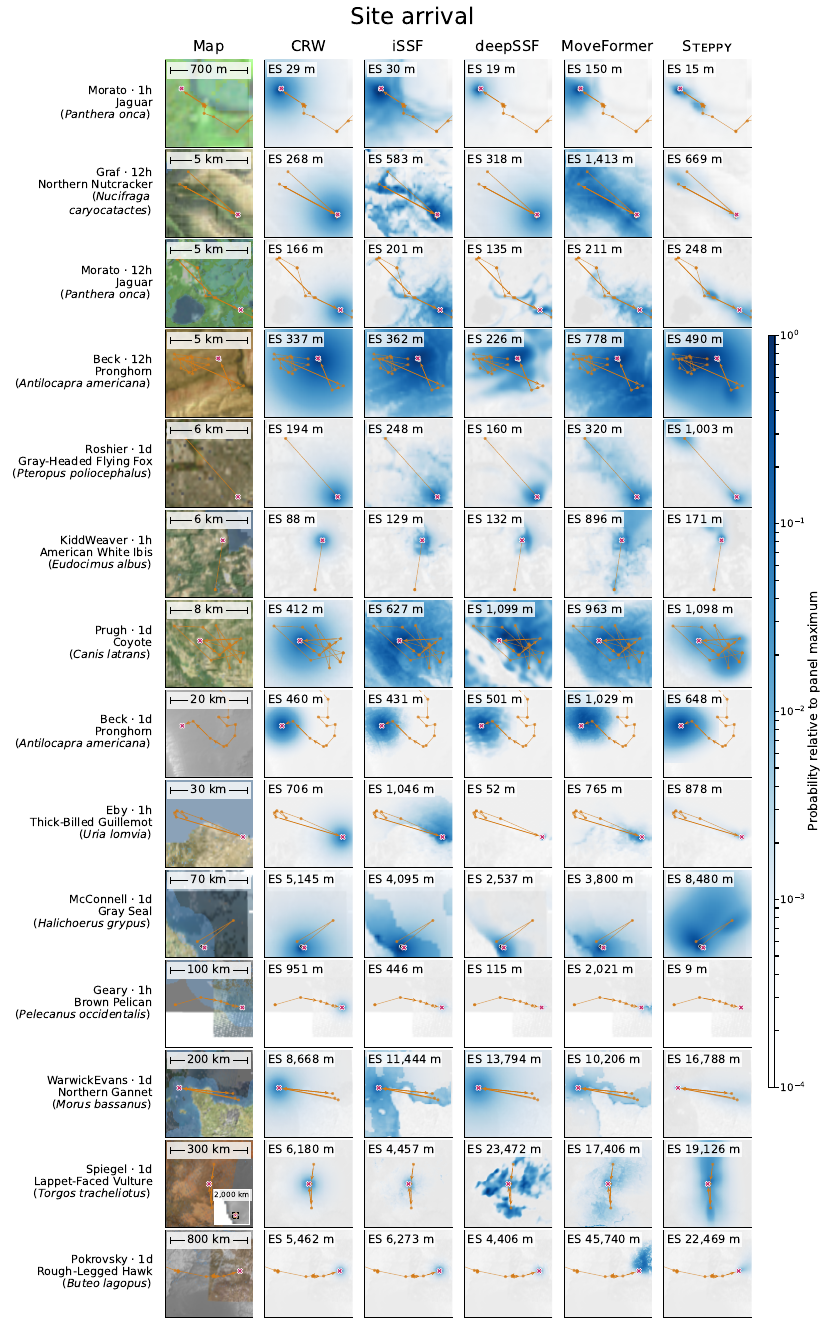}
    \label{fig:arrival}
\end{figure}

\subsubsection{Departure}
\label{departure}

\begin{figure}[h!]
    \centering
    \includegraphics[width=0.96\linewidth]{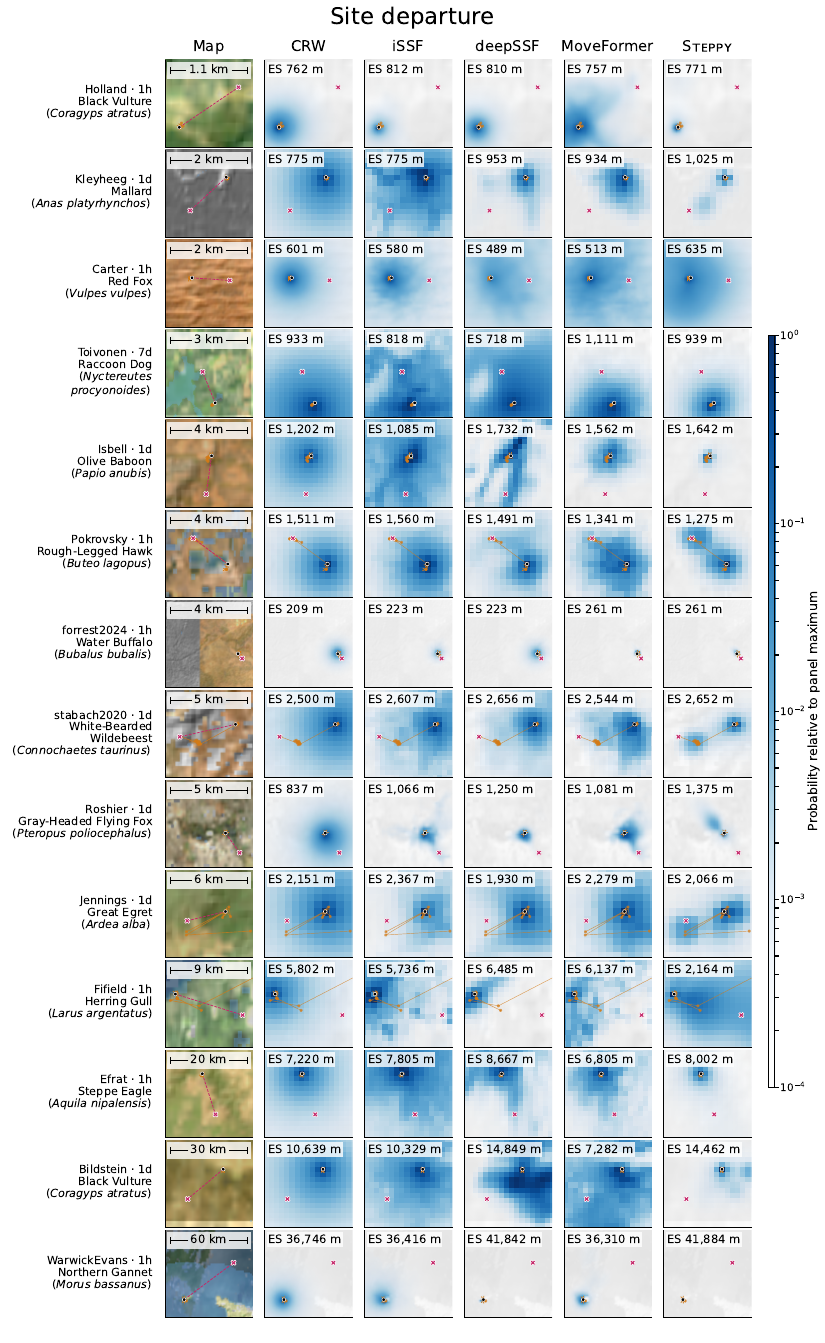}
    \label{fig:departure}
\end{figure}

\subsubsection{Continuation}
\label{continuation}

\begin{figure}[h!]
    \centering
    \includegraphics[width=0.96\linewidth]{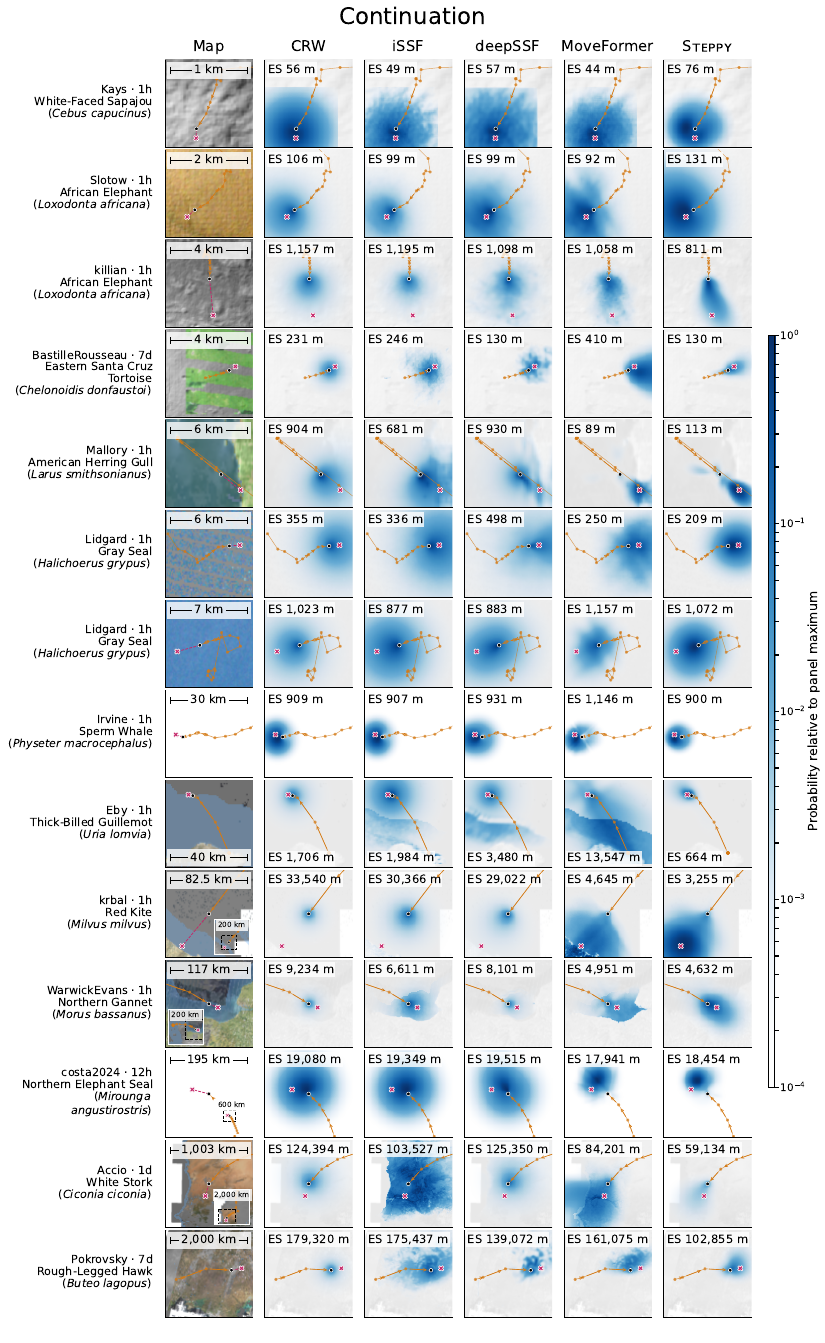}
    \label{fig:continuation}
\end{figure}

\subsubsection{Residence}
\label{residence}

\begin{figure}[h!]
    \centering
    \includegraphics[width=0.96\linewidth]{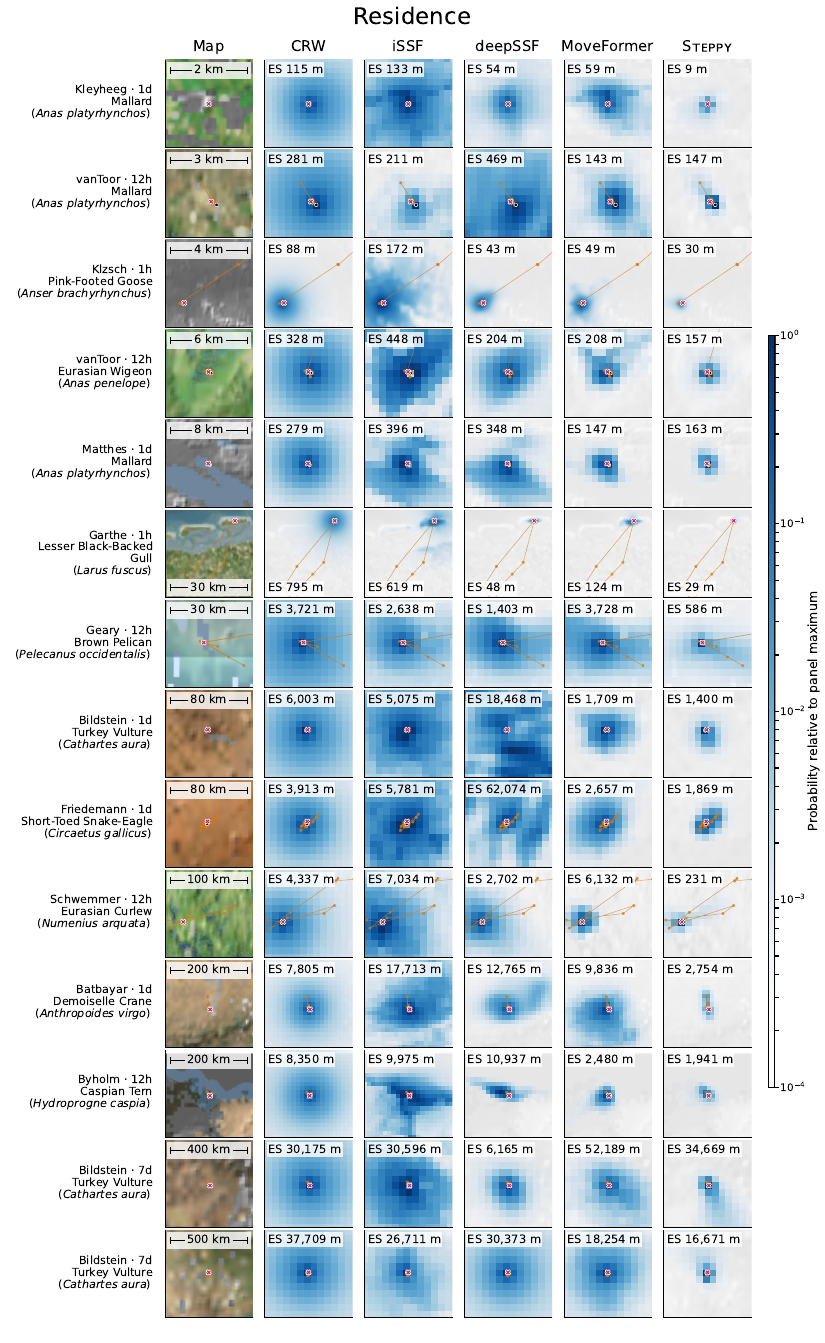}
    \label{fig:residence}
\end{figure}

\end{document}

%% file: math_commands.tex
\usepackage{amsmath,amsfonts,bm}

\def\eqref#1{equation~\ref{#1}}

\def\1{\bm{1}}

\DeclareMathAlphabet{\mathsfit}{\encodingdefault}{\sfdefault}{m}{sl}
\SetMathAlphabet{\mathsfit}{bold}{\encodingdefault}{\sfdefault}{bx}{n}



%% file: figs_latex/method.tex
\begin{figure}[t]
    \centering
\includegraphics[width=\linewidth]{figs/steppy-v5.pdf}
    \vspace{-20pt}
    \caption{
    \small
    \textbf{\method{} model architecture.} \method{} generates probabilistic forecasts of where an animal is likely to be $\tau$ units of time in the future. 
    \textbf{Inputs (bottom):} \method's predictions are conditioned on the forecast horizon $\tau$, the animal's taxonomic information, a population-level spatial scale, and the animal's $N$ recent movements, represented as a sequence of discrete spatiotemporal observations recorded by GPS. 
    \textbf{Encoder (middle):} Each input is tokenized and input to a transformer encoder. Observations receive a relative spatiotemporal encoding based on their distance from each other in world coordinates and time, allowing them to attend to other steps based on their spatial and temporal distance from each other. 
    The encoder uses a causal self-attention mask that ensures observations only attend to observations that occur before them.
    \textbf{Decoder (top):} The hidden representation of each observation token is combined with random Fourier basis features of candidate locations to produce a spatial  prediction of where the animal will be $\tau$ units of time in the future.
    }
    \vspace{-5pt}
    \label{fig:method}
\end{figure}

%% file: figs_latex/results.tex
\begin{figure}[t]
    \centering
    \includegraphics[width=\linewidth]{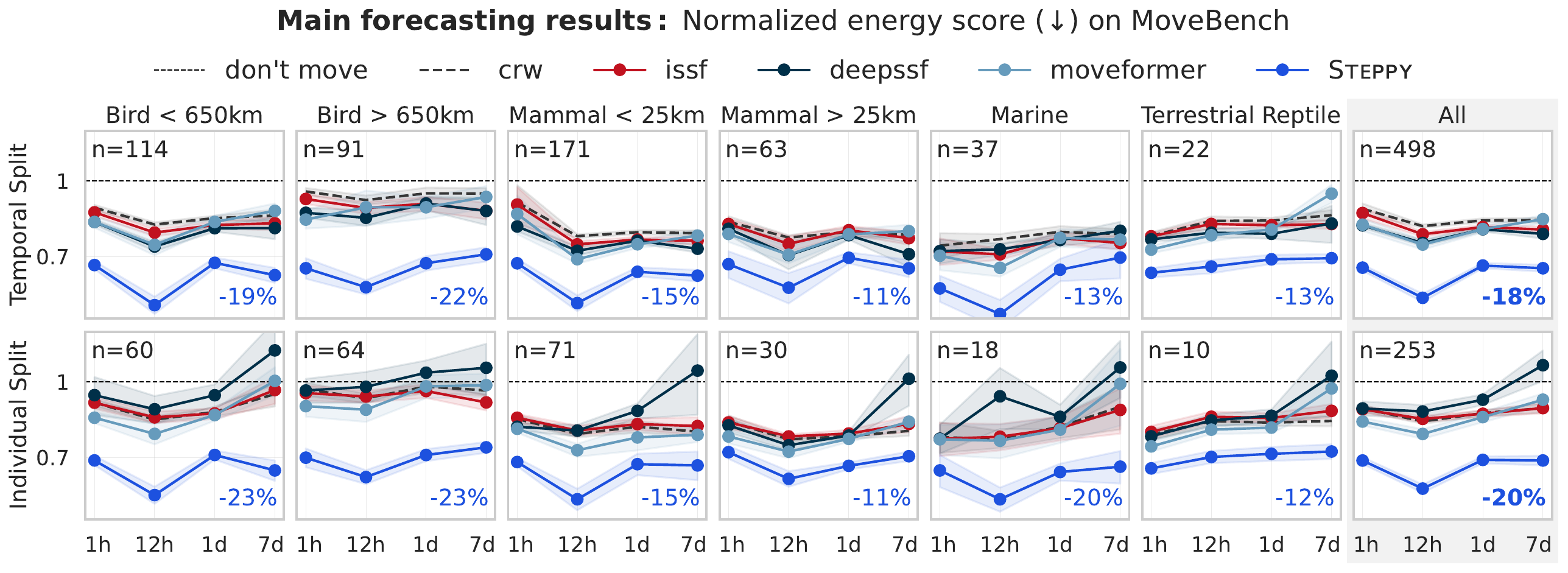}
    \vspace{-20pt}
    \caption{
    \small\textbf{Probabilistic forecasting results on \movebench.} Results comprise 110 species aggregated by taxonomy and median per-study maximum movement distance. Lower normalized energy scores are better. The top row is the \movebench{} \textit{temporal split}, containing held-out future time points of individuals in the training set. The bottom row is the \movebench{} \textit{individual split}, containing held-out individuals that were not seen during training.
    \textbf{\method{} outperforms existing state-of-the-art wildlife movement forecasting methods significantly, displaying strong generalization to future time points and new individuals simultaneously}. It is more accurate for every taxonomic grouping and every forecast horizon in \movebench, and is the only method to consistently outperform the correlated random walk (CRW) baseline in every scenario. On average, \method{} produces 18\% better forecasts than the next-best method for held-out future time points of individuals that occur in the training data, and 20\% better forecasts for held-out individuals that do not. }
    \label{fig:mainresults}
\end{figure}

%% file: figs_latex/breakdown.tex
\begin{figure}[t]
    \centering
    \includegraphics[width=\linewidth]{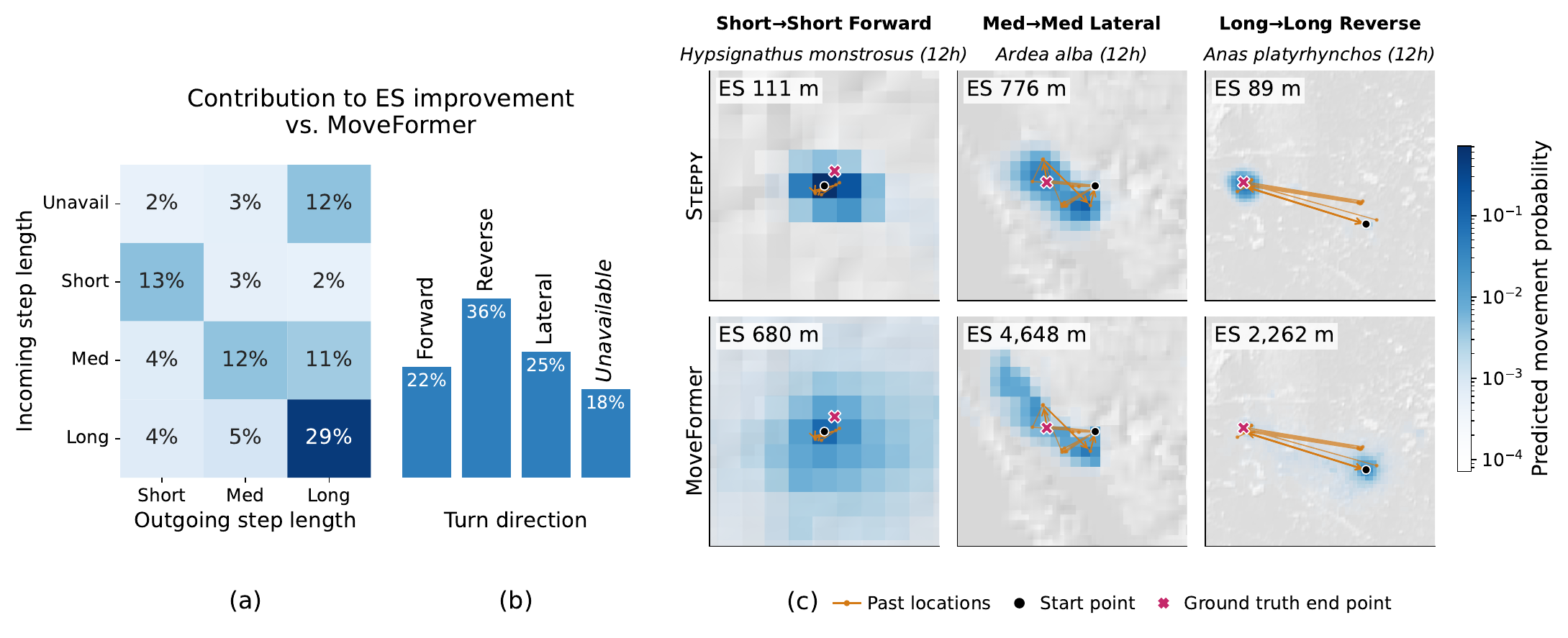}
    \vspace{-20pt}
    \caption{
    \small
    \textbf{Performance improvement breakdown.} We stratify test predictions of \method{} and the next best method, MoveFormer, by \textbf{(a)} step length, \ie{} distance between subsequent observations (short, medium, and long)  and \textbf{(b)} turn direction, \ie{} change in bearing between steps (forward, lateral, and reverse), and compute the contribution of each to \method's overall energy score improvement. Predictions where recent step length is maintained (\eg a long step followed by another long step), and where heading is reversed, are the largest contributing categories. In \textbf{(c)}, we visualize examples. In the short$\rightarrow$short and medium$\rightarrow$medium cases, \method{} makes use of recent context to predict tighter distributions around recent movement locations than MoveFormer, improving its forecast accuracy. In the long$\rightarrow$long reverse case, \method{} uses recent historical examples to predict the animal will return to a recent location it has revisited several times.}
    \label{fig:transitions}
    \vspace{-15pt}
\end{figure}

%% file: tables/ablations.tex
\begin{wraptable}{R}{0.48\textwidth}
\vspace{-25pt}
  \centering
  \caption{\textsc{Steppy} ablations.}
  \label{tab:ablations}
  \begingroup
  \small
  \setlength{\tabcolsep}{3pt}
  \renewcommand{\arraystretch}{1.03}
  \begin{tabularx}{\linewidth}{@{}Xrr@{}}
    \toprule
    \multirow{2}{*}{Component ablated} & \multicolumn{2}{c}{$\Delta ES\,(\downarrow)$} \\
    & Temporal & Individual \\
    \midrule
    Observation tokens & & \\
    \quad $\rightarrow$ No date & $+0.2\%$ & $+0.1\%$ \\
    \quad $\rightarrow$ No time & $+2.4\%$ & $+2.3\%$ \\
    \quad $\rightarrow$ No features & $+2.3\%$ & $+1.8\%$ \\
    \quad $\rightarrow$ Use MoveFormer rep & $+0.0\%$ & $+1.0\%$ \\
    \quad $\rightarrow$ Truncate at gaps & $+12.6\%$ & $+11.3\%$ \\
    \quad $\rightarrow$ Use $\tau$-horizon steps & $+2.1\%$ & $+1.8\%$ \\
    \addlinespace[3pt]
    Taxonomy input & $+0.4\%$ & $+1.2\%$ \\
    Scale input & $+0.4\%$ & $-0.3\%$ \\
    \addlinespace[3pt]
    Space/time RPE & & \\
    \quad $\rightarrow$ Space only & $+1.9\%$ & $+1.4\%$ \\
    \quad $\rightarrow$ Time only (XY feat) & $+3.9\%$ & $+3.0\%$ \\
    \quad $\rightarrow$ None (XY + PE) & $+4.4\%$ & $+3.4\%$ \\
    \addlinespace[3pt]
    Decoder & & \\
    \quad $\rightarrow$ $\Delta x,\Delta y$ regression & $+75.0\%$ & $+64.6\%$ \\
    \quad $\rightarrow$ MoveFormer head & $+4.5\%$ & $+5.0\%$ \\
    \quad $\rightarrow$ Linear layer & $+0.3\%$ & $+0.1\%$ \\
    \addlinespace[3pt]
    Cross-study training & $+12.4\%$ & $+9.5\%$ \\
    Cross-horizon training & $+1.8\%$ & $+1.5\%$ \\
    Continuous horizon training & $+0.5\%$ & $+0.3\%$ \\
    Extra training data & $+6.3\%$ & $+4.9\%$ \\
    \bottomrule
  \end{tabularx}
  \endgroup
  \vspace{-20pt}
\end{wraptable}

%% file: figs_latex/context.tex
\begin{figure}[t]
    \centering    \includegraphics[width=\linewidth]{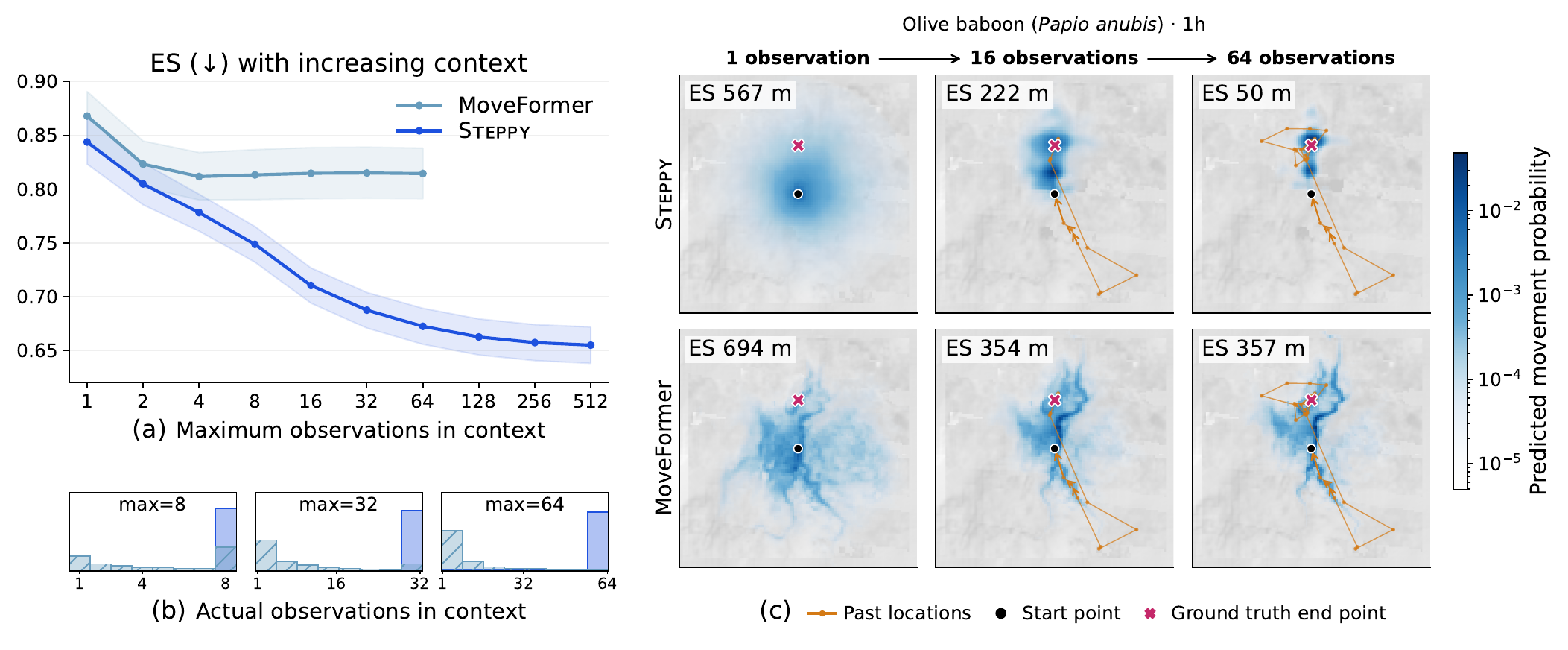}
    \vspace{-22.5pt}
    \caption{\small
    \textbf{Effects of longer observation context on forecasting accuracy.} \textbf{(a)} We truncate the maximum amount of context available to \method{} and MoveFormer at test time and evaluate the effects on forecasting accuracy. Both methods perform similarly with no historical context (\ie,  with 1 observation in context). As more context is available, \method's predictions improve considerably
    while MoveFormer's improvements  are more modest.
    \textbf{(b)} \method{} and MoveFormer pack their context windows differently; in particular, when there are large temporal gaps in observation history, \method{} retains all of them, while  MoveFormer discards observations preceding a gap, resulting in shorter actual sequences on average. 
    \textbf{(c)} Qualitative examples of predictions with increasing context. Each panel represents the same test example, with predictions from \method{} and MoveFormer made with different amounts of context. As \method{} receives more context from recent movements, its predictions get progressively tighter around locations that are consistent with recent spatial patterns, whereas MoveFormer's predictions remain diffuse within a broader area of recent movement.}
    \label{fig:context}
    \vspace{-15pt}
\end{figure}